%% file: main.tex
\documentclass[11pt,a4paper]{amsart}

\usepackage[margin=1in]{geometry}
\usepackage{amsmath,amssymb,amsthm,mathtools}
\usepackage[authoryear,round]{natbib}
\usepackage{booktabs}
\usepackage{graphicx}
\graphicspath{{figures/}}
\usepackage{xcolor}
\definecolor{navy}{RGB}{24,58,107}
\usepackage[colorlinks=true,linkcolor=navy,citecolor=navy,urlcolor=navy]{hyperref}

\numberwithin{equation}{section}

\theoremstyle{plain}
\newtheorem{theorem}{Theorem}[section]
\newtheorem{lemma}[theorem]{Lemma}
\newtheorem{proposition}[theorem]{Proposition}
\newtheorem{corollary}[theorem]{Corollary}

\theoremstyle{definition}

\newtheorem{assumption}[theorem]{Assumption}

\theoremstyle{remark}
\newtheorem{remark}[theorem]{Remark}

\DeclareMathOperator{\tr}{tr}
\DeclareMathOperator{\sgn}{sgn}
\DeclareMathOperator{\diag}{diag}
\DeclareMathOperator{\Var}{Var}
\DeclareMathOperator{\Cov}{Cov}

\newcommand{\R}{\mathbb{R}}
\newcommand{\E}{\mathbb{E}}
\newcommand{\Prob}{\mathbb{P}}
\newcommand{\cA}{\mathcal{A}}
\newcommand{\cD}{\mathcal{D}}

\newcommand{\cM}{\mathcal{M}}
\newcommand{\cN}{\mathcal{N}}
\newcommand{\cS}{\mathcal{S}}
\newcommand{\bx}{\boldsymbol{x}}
\newcommand{\bw}{\boldsymbol{w}}
\newcommand{\bmu}{\boldsymbol{\mu}}
\newcommand{\bSigma}{\boldsymbol{\Sigma}}
\newcommand{\bI}{\boldsymbol{I}}
\newcommand{\bu}{\boldsymbol{u}}
\newcommand{\bz}{\boldsymbol{z}}
\newcommand{\beps}{\boldsymbol{\varepsilon}}
\newcommand{\norm}[1]{\left\|#1\right\|}
\newcommand{\abs}[1]{\left|#1\right|}

\makeatletter
\def\@setaddresses{\relax}
\renewcommand{\@setauthors}{%
  \begingroup
  \def\thanks{\protect\thanks@warning}%
  \trivlist
  \centering\footnotesize \@topsep30\p@\relax
  \advance\@topsep by -\baselineskip
  \item\relax
  \author@andify\authors
  \def\\{\protect\linebreak}%
  {\scshape \authors}%
  \ifx\@empty\addresses\else
    \par\vspace{4pt}%
    {\normalfont\itshape\small Independent researcher}%
  \fi
  \endtrivlist
  \endgroup
}
\makeatother

\title[Random Forests in HDLSS Settings]{%
  Asymptotic Properties and Bias-Corrected Oblique Extensions of Random Forests in High-Dimension, Low-Sample-Size Settings%
}
\author{Yugo Nakayama}
\address{Independent researcher}


\begin{document}

\begin{abstract}
We analyze two-class random forests in the high-dimension, low-sample-size (HDLSS) regime, where the feature dimension $d \to \infty$ while class sample sizes $n_1, n_2$ remain fixed. First, we prove that axis-aligned random forests fail under dense weak signals: any tree on $n = n_1 + n_2$ points inspects at most $n - 1$ coordinates---and a forest of $B$ trees inspects at most $B(n - 1)$---so the balanced error converges to $1/2$ whenever the maximum coordinate-wise signal-to-noise ratio vanishes, even as $\Delta^2 = \|\bmu_1 - \bmu_2\|^2 \to \infty$. We also show combinatorially that greedy Gini splitting selects spurious pure-noise splits with zero training impurity with probability tending to one. Second, we examine depth-$1$ mean-difference oblique random forests (ORFs). Although oblique splits lift the coordinate bottleneck, standard ORFs inherit an HDLSS bias proportional to $\tr(\bSigma_1)/n_1 - \tr(\bSigma_2)/n_2$, causing class collapse under heteroscedasticity or imbalance; moreover, bootstrap resampling amplifies this bias by $(2n_i - 1)/n_i$. Third, we propose a bias-corrected oblique random forest (BC-ORF) combining subsampling without replacement with an exact finite-sample trace correction, and prove its consistency under mild non-strongly spiked eigenvalue conditions. Under a strongly spiked eigenvalue model, we derive BC-ORF's exact non-zero limiting error and show that dual-space spike deflation restores consistency. Synthetic experiments (including single-point outlier contamination) and leakage-free cross-validation on three public microarray benchmarks (Leukemia, CNS, GLI-85) support the theory and clarify when subsampling ensembles and deflation improve generalization.
\end{abstract}

\maketitle

\input{sections/01_intro}
\input{sections/02_setup}
\input{sections/03_axis_aligned_failure}
\input{sections/04_oblique_rf}
\input{sections/05_bias_corrected_orf}
\input{sections/06_numerical}
\input{sections/07_discussion}

\section*{Acknowledgments}
Parts of the drafting and technical editing of this manuscript were assisted by Google's Gemini Neon. The author takes full responsibility for the correctness of all mathematical statements, proofs, and numerical results.

\bibliographystyle{plainnat}
\bibliography{references}

\end{document}

%% file: sections/01_intro.tex
\section{Introduction}\label{sec:intro}

High-dimension, low-sample-size (HDLSS) data---where the feature dimension $d$ far exceeds the total sample size $n$---arise routinely in genomics, medical imaging, chemometrics, and signal processing. Classical multivariate theory, which lets $n \to \infty$ for fixed $d$, fails to capture the geometry of such data. In their seminal work, \citet{hall2005geometric} introduced the HDLSS asymptotic framework ($d \to \infty$ with $n$ fixed) and revealed that high-dimensional observations concentrate near the vertices of a regular simplex. Subsequent studies broadened this geometric representation under weaker moment and mixing conditions \citep{ahn2007high,jung2009pca,yata2012effective,aoshima2018survey}.

This geometric perspective has reshaped high-dimensional classification theory. Early work analyzed linear discriminant analysis (LDA) and naive Bayes rules when $d \gg n$ \citep{bickel2004some,fan2008high,fan2008sure}, alongside sparse discriminant methods \citep{donoho2008higher,cai2011direct,mai2012direct}. Within the strict HDLSS regime, researchers studied distance-weighted discrimination \citep{marron2007distance,qiao2010weighted}, relative classifier performance and scale-adjusted or transformed distance classifiers \citep{hall2008theoretical,chan2009scale,dutta2016some}, and quadratic or distance-based discriminant rules (DBDA) \citep{aoshima2011two,aoshima2014distance,aoshima2015asymptotic,aoshima2019distance}. A parallel line of work examined the support vector machine (SVM) in HDLSS settings: \citet{nakayama2017support} proved that the hard-margin linear SVM suffers from a severe bias driven by unequal covariance traces or imbalanced sample sizes, and proposed a bias-corrected SVM (BC-SVM) to eliminate it. Later work extended this bias-correction framework to the Gaussian kernel SVM \citep{nakayama2020bias}, imbalanced soft-margin regimes \citep{nakayama2022support}, and strongly spiked eigenvalue (SSE) covariance models \citep{nakayama2026spiked}.

Despite this extensive literature on linear, kernel, and distance-based classifiers, the behavior of random forests \citep{breiman2001random} in the strict HDLSS regime ($d \to \infty$ with $n$ fixed) remains largely uncharacterized. Existing theoretical analyses of random forests---including adaptive nearest-neighbor interpretations \citep{lin2006random}, quantile and extremely randomized variants \citep{meinshausen2006quantile,geurts2006extremely,ishwaran2010consistency}, consistency proofs for simplified and original CART-based forests \citep{biau2008consistency,biau2012analysis,scornet2015consistency,biau2016random,scornet2016random}, inferential central limit theorems \citep{mentch2016quantifying,wager2018estimation}, high- and ultrahigh-dimensional convergence rates \citep{klusowski2021sharp,chi2022asymptotic,klusowski2024large}, and convergence rates for oblique regression trees \citep{cattaneo2024convergence}---all let the sample size $n \to \infty$, typically under sparsity or low-dimensional structural assumptions. On the applied side, high-dimensional modifications such as enriched random forests \citep{amaratunga2008enriched} and weighted small-subspace forests \citep{xu2012classifying} mitigate noisy coordinates by up-weighting marginally informative features, but they rely on sparse feature screening and cannot overcome dense weak signals when $n$ is fixed.

In this paper, we develop a systematic asymptotic theory for random forests in HDLSS two-class classification and propose a provably consistent modification. Our contributions are fourfold:

\begin{enumerate}
  \item \emph{Breakdown of axis-aligned random forests.} We prove that any axis-aligned decision tree built on $n = n_1 + n_2$ observations inspects at most $n - 1$ coordinates, and any forest of $B$ axis-aligned trees inspects at most $B(n - 1)$ coordinates. Under dense weak signals---where the maximum coordinate-wise signal-to-noise ratio vanishes while the total squared mean separation $\Delta^2 = \|\bmu_1 - \bmu_2\|^2$ diverges---the balanced misclassification rate of every axis-aligned tree and fixed-$B$ forest converges to $1/2$ (Theorem~\ref{thm:axis_bottleneck} and Corollary~\ref{cor:forest_bottleneck}). Moreover, we prove an exact combinatorial result showing that greedy Gini splitting \citep{breiman1984classification} selects a pure-noise coordinate that perfectly separates the training data at the root node with probability tending to $1$ as $d \to \infty$ (Theorem~\ref{thm:spurious_split}).

  \item \emph{Bias and bootstrap amplification in oblique random forests.} Building on the random subspace method \citep{ho1998random}, random linear-combination trees (Forest-RC; \citealp{breiman2001random}), and oblique, rotated, canonical-correlation, and sparse-projection forests \citep{rodriguez2006rotation,menze2011oblique,rainforth2015canonical,blaser2016random,cannings2017random,tomita2020sparse}, we analyze depth-$1$ mean-difference oblique decision stump ensembles (ORFs). Using the HDLSS geometric framework, we prove that standard mean-difference ORFs incur a systematic bias proportional to $\tr(\bSigma_1)/n_1 - \tr(\bSigma_2)/n_2$, causing complete misclassification of one class when the bias exceeds $\Delta^2$ (Theorem~\ref{thm:orf_failure}). We also prove that standard bootstrap resampling multiplies this bias by a factor of $(2n_i - 1)/n_i$, nearly doubling the distortion relative to full-sample estimates (Lemma~\ref{lem:bootstrap_inflation}).

  \item \emph{Bias-corrected oblique random forest (BC-ORF) and consistency.} Drawing on the distance-based discriminant rule (DBDA) of \citet{aoshima2011two,aoshima2014distance} and the bias-correction principle of \citet{nakayama2017support}, we propose BC-ORF, which combines subsampling without replacement, random feature subspaces, and an exact finite-sample trace-bias correction at each split node. We prove that BC-ORF achieves exact unbiasedness in expectation for any $n_1, n_2 \ge 2$ and is asymptotically consistent as $d \to \infty$ under mild non-strongly spiked eigenvalue (NSSE) conditions, without requiring equal covariance traces or balanced sample sizes (Theorem~\ref{thm:bcorf_consistency}). Furthermore, we demonstrate numerically that computing the trace correction independently within each tree's subsample makes BC-ORF dramatically more robust than a single BC-DBDA classifier under outlier contamination.

  \item \emph{Spiked eigenvalue analysis and deflation.} Extending the analysis to strongly spiked eigenvalue (SSE) models \citep{yata2013pca,aoshima2018two,nakayama2026spiked}, we show that a leading spike orthogonal to $\bmu_1 - \bmu_2$ induces random inner-product limits and degrades BC-ORF to a non-zero limiting error rate (Theorem~\ref{thm:spiked_limit}). We then introduce a dual-space deflated BC-ORF that removes the leading spike subspace and restores asymptotic consistency (Theorem~\ref{thm:deflated_consistency}).
\end{enumerate}

The remainder of the paper is organized as follows. Section~\ref{sec:setup} formalizes the HDLSS two-class model, notation, and regularity assumptions. Section~\ref{sec:axis} establishes the theoretical breakdown of axis-aligned trees and random forests. Section~\ref{sec:orf} analyzes standard oblique random forests and quantifies the bootstrap bias amplification. Section~\ref{sec:bcorf} introduces BC-ORF, proves its asymptotic consistency under NSSE models, and analyzes its behavior and deflation under SSE models. Section~\ref{sec:numerical} presents four simulation studies---including comparisons with single BC-DBDA, sparse-projection ORF, and outlier contamination---together with a real-data benchmark on three public microarray datasets, and Section~\ref{sec:discussion} concludes with practical implications and open directions.

%% file: sections/02_setup.tex
\section{Model Setup and Preliminaries}\label{sec:setup}

Consider two $d$-dimensional populations $\pi_1$ and $\pi_2$ with unknown mean vectors $\bmu_i \in \R^d$ and positive-definite covariance matrices $\bSigma_i \in \R^{d \times d}$ ($i = 1, 2$). Suppose we observe independent training samples
\[
  \cD_1 = \{\bx_{11}, \dots, \bx_{1n_1}\} \subset \pi_1, \qquad
  \cD_2 = \{\bx_{21}, \dots, \bx_{2n_2}\} \subset \pi_2,
\]
and write $\cD_n = \cD_1 \cup \cD_2$ for the combined training set of total size $n = n_1 + n_2$. Throughout the paper, we assume $n_1 \ge 2$ and $n_2 \ge 2$ are fixed constants while the dimension $d \to \infty$. Let $\bx_0 \in \R^d$ denote a new test observation drawn independently of $\cD_n$ from either $\pi_1$ or $\pi_2$.

For a classifier $\widehat{g}: \R^d \to \{1, 2\}$ constructed from $\cD_n$ (and possibly independent algorithmic randomness $\Theta$), we define the class-specific misclassification rates and the balanced misclassification rate by
\begin{equation}\label{eq:error_rates}
  e(1) = \Prob(\widehat{g}(\bx_0) = 2 \mid \bx_0 \in \pi_1), \qquad
  e(2) = \Prob(\widehat{g}(\bx_0) = 1 \mid \bx_0 \in \pi_2), \qquad
  \bar{e} = \frac{1}{2}\bigl(e(1) + e(2)\bigr).
\end{equation}
Here, the probabilities are taken jointly over the training data $\cD_n$, the test point $\bx_0$, and any internal randomization $\Theta$ of the forest. We say that $\widehat{g}$ is \emph{asymptotically consistent} in the HDLSS limit if $e(1) \to 0$ and $e(2) \to 0$ as $d \to \infty$.

Let $\bmu_1 - \bmu_2 = (\delta_1, \dots, \delta_d)^\top$ and denote the squared Euclidean distance between the two population means by
\[
  \Delta^2 = \norm{\bmu_1 - \bmu_2}^2 = \sum_{r=1}^d \delta_r^2.
\]
For each class $i \in \{1, 2\}$, let the spectral decomposition of $\bSigma_i$ be
\[
  \bSigma_i = \sum_{j=1}^d \lambda_{ij} \bu_{ij}\bu_{ij}^\top,
\]
where $\lambda_{i1} \ge \lambda_{i2} \ge \dots \ge \lambda_{id} > 0$ are the eigenvalues and $\bu_{i1}, \dots, \bu_{id} \in \R^d$ are the corresponding orthonormal eigenvectors. We write $\bx_{ij} = \bmu_i + \bSigma_i^{1/2}\bz_{ij}$, where $\bz_{ij} = (z_{ij1}, \dots, z_{ijd})^\top$ satisfies $\E[\bz_{ij}] = \boldsymbol{0}$ and $\Cov(\bz_{ij}) = \bI_d$.

Following \citet{aoshima2015asymptotic} and \citet{nakayama2017support}, we introduce the following regularity conditions on the fourth-order moments and the eigenstructure of $\bSigma_i$.

\begin{assumption}[Moment structure]\label{ass:moment}
For each $i \in \{1, 2\}$, the standardized random vector $\bz_{ij} = (z_{ij1}, \dots, z_{ijd})^\top$ has independent components with $\E[z_{ijr}] = 0$, $\E[z_{ijr}^2] = 1$, and uniformly bounded fourth moments $\sup_{r \ge 1} \E[z_{ijr}^4] \le M_4 < \infty$.
\end{assumption}

\begin{assumption}[Non-strongly spiked eigenvalue (NSSE) condition]\label{ass:nsse}
As $d \to \infty$, the mean separation $\Delta^2$ and the covariance matrices $\bSigma_1, \bSigma_2$ satisfy
\begin{equation}\label{eq:nsse_cond}
  \frac{\tr(\bSigma_i^2)}{\Delta^4} \to 0 \qquad (i = 1, 2).
\end{equation}
\end{assumption}

Note that Assumption~\ref{ass:nsse} is considerably weaker than assuming $\tr(\bSigma_i) = o(\Delta^2)$. For example, if $\bSigma_i = \sigma_i^2 \bI_d$, then $\tr(\bSigma_i) = \sigma_i^2 d$ and $\tr(\bSigma_i^2) = \sigma_i^4 d$. Thus~\eqref{eq:nsse_cond} holds whenever $\Delta^2 / d^{1/2} \to \infty$ (for instance, $\Delta^2 \asymp d^{3/4}$), even though $\tr(\bSigma_i)$ grows much faster than $\Delta^2$. This is precisely the regime in which standard linear classifiers suffer severe bias while bias-corrected rules remain consistent \citep{aoshima2011two,aoshima2014distance,nakayama2017support}.

Before analyzing random forests, we record standard quadratic-form moment bounds under Assumption~\ref{ass:moment}.

\begin{lemma}[Moments of high-dimensional quadratic forms]\label{lem:quad_moments}
Let $\bx, \bx' \in \R^d$ be independent copies of $\bSigma^{1/2}\bz$, where $\bz$ satisfies Assumption~\ref{ass:moment} with fourth-moment bound $M_4$, and let $\boldsymbol{A} \in \R^{d \times d}$ be any deterministic symmetric matrix. Then:
\begin{enumerate}
  \item $\E[\bx^\top \boldsymbol{A} \bx] = \tr(\boldsymbol{A}\bSigma)$ and $\E[(\bx^\top \boldsymbol{A} \bx')^2] = \tr(\boldsymbol{A}\bSigma\boldsymbol{A}\bSigma)$.
  \item $\Var(\bx^\top \boldsymbol{A} \bx) \le (M_4 + 2)\tr(\boldsymbol{A}\bSigma\boldsymbol{A}\bSigma)$. In particular, for $\boldsymbol{A} = \bI_d$,
  \begin{equation}\label{eq:norm_var}
    \E\!\left[\norm{\bx}^2\right] = \tr(\bSigma), \qquad \Var\!\left(\norm{\bx}^2\right) \le (M_4 + 2)\tr(\bSigma^2).
  \end{equation}
  \item For any deterministic vector $\boldsymbol{v} \in \R^d$, $\E[\boldsymbol{v}^\top \bx] = 0$ and $\Var(\boldsymbol{v}^\top \bx) = \boldsymbol{v}^\top \bSigma \boldsymbol{v} \le \lambda_1(\bSigma)\norm{\boldsymbol{v}}^2 \le \tr(\bSigma^2)^{1/2}\norm{\boldsymbol{v}}^2$.
\end{enumerate}
\end{lemma}

\begin{proof}
Let $\boldsymbol{B} = \bSigma^{1/2}\boldsymbol{A}\bSigma^{1/2} = (b_{rs})_{r,s=1}^d$, which is symmetric, so that $\bx^\top \boldsymbol{A} \bx = \bz^\top \boldsymbol{B} \bz = \sum_{r,s=1}^d b_{rs} z_r z_s$.

\emph{Part 1.} Since $\E[z_r z_s] = \delta_{rs}$,
\[
  \E[\bx^\top \boldsymbol{A} \bx] = \sum_{r,s=1}^d b_{rs}\E[z_r z_s] = \sum_{r=1}^d b_{rr} = \tr(\boldsymbol{B}) = \tr(\boldsymbol{A}\bSigma).
\]
Similarly, by independence of $\bz$ and $\bz'$,
\[
  \E[(\bx^\top \boldsymbol{A} \bx')^2] = \sum_{r,s,r',s'} b_{rs} b_{r's'} \E[z_r z_{r'}]\,\E[z'_s z'_{s'}]
  = \sum_{r,s=1}^d b_{rs}^2 = \tr(\boldsymbol{B}^2) = \tr(\boldsymbol{A}\bSigma\boldsymbol{A}\bSigma).
\]

\emph{Part 2.} Using $\Var(Y) = \E[Y^2] - (\E[Y])^2$ with $Y = \sum_{r,s} b_{rs} z_r z_s$, we expand the fourth-order sum:
\[
  \E[Y^2] = \sum_{r,s,r',s'} b_{rs} b_{r's'} \E[z_r z_s z_{r'} z_{s'}].
\]
Because the coordinates of $\bz$ are independent with mean zero, $\E[z_r z_s z_{r'} z_{s'}]$ vanishes unless indices pair up. There are four non-zero index patterns:
\begin{itemize}
  \item All four equal ($r = s = r' = s'$): contributes $\sum_{r=1}^d b_{rr}^2 \E[z_r^4]$.
  \item $r = s \neq r' = s'$: contributes $\sum_{r \neq r'} b_{rr} b_{r'r'} \E[z_r^2]\E[z_{r'}^2] = \sum_{r \neq r'} b_{rr} b_{r'r'}$.
  \item $r = r' \neq s = s'$: contributes $\sum_{r \neq s} b_{rs}^2 \E[z_r^2]\E[z_s^2] = \sum_{r \neq s} b_{rs}^2$.
  \item $r = s' \neq s = r'$: by symmetry $b_{rs} = b_{sr}$, contributes $\sum_{r \neq s} b_{rs}^2$.
\end{itemize}
Meanwhile, $(\E[Y])^2 = \bigl(\sum_{r=1}^d b_{rr}\bigr)^2 = \sum_{r=1}^d b_{rr}^2 + \sum_{r \neq r'} b_{rr} b_{r'r'}$. Subtracting $(\E[Y])^2$ cancels the $r = s \neq r' = s'$ term exactly and yields
\begin{align*}
  \Var(\bx^\top \boldsymbol{A} \bx)
  &= \sum_{r=1}^d b_{rr}^2 \bigl(\E[z_r^4] - 1\bigr) + 2 \sum_{r \neq s} b_{rs}^2 \\
  &= \sum_{r=1}^d b_{rr}^2 \bigl(\E[z_r^4] - 3\bigr) + 2 \sum_{r=1}^d \sum_{s=1}^d b_{rs}^2.
\end{align*}
Since $\E[z_r^4] \le M_4$, we have $\E[z_r^4] - 3 \le M_4$, and $\sum_{r=1}^d b_{rr}^2 \le \sum_{r,s} b_{rs}^2 = \tr(\boldsymbol{B}^2)$. Thus
\[
  \Var(\bx^\top \boldsymbol{A} \bx) \le (M_4 + 2)\tr(\boldsymbol{B}^2) = (M_4 + 2)\tr(\boldsymbol{A}\bSigma\boldsymbol{A}\bSigma).
\]
Setting $\boldsymbol{A} = \bI_d$ immediately gives~\eqref{eq:norm_var}.

\emph{Part 3.} Linearity gives $\E[\boldsymbol{v}^\top \bx] = \boldsymbol{v}^\top \E[\bx] = 0$ and $\Var(\boldsymbol{v}^\top \bx) = \E[\boldsymbol{v}^\top \bx \bx^\top \boldsymbol{v}] = \boldsymbol{v}^\top \bSigma \boldsymbol{v}$. By the Rayleigh quotient bound, $\boldsymbol{v}^\top \bSigma \boldsymbol{v} \le \lambda_1(\bSigma)\norm{\boldsymbol{v}}^2$. Finally, because $\bSigma$ is positive definite, $\lambda_1(\bSigma)^2 \le \sum_{j=1}^d \lambda_j(\bSigma)^2 = \tr(\bSigma^2)$, so taking square roots yields $\lambda_1(\bSigma) \le \tr(\bSigma^2)^{1/2}$.
\end{proof}

%% file: sections/03_axis_aligned_failure.tex
\section{Asymptotic Breakdown of Axis-Aligned Random Forests}\label{sec:axis}

A standard random forest \citep{breiman2001random} averages $B$ randomized classification trees trained on bootstrap samples from $\cD_n$. At each internal node of a tree, the CART algorithm \citep{breiman1984classification} draws a random subset $\cM \subset \{1, \dots, d\}$ of $m_{\mathrm{try}}$ candidate coordinates and selects the single coordinate $r \in \cM$ and threshold $t \in \R$ that maximize the reduction in Gini impurity.

We identify two distinct theoretical mechanisms that cause axis-aligned trees and random forests to fail in the HDLSS regime: (i) a structural \emph{coordinate bottleneck} under dense weak signals, and (ii) a \emph{spurious perfect-separation} phenomenon under greedy Gini splitting.

\subsection{The Coordinate Bottleneck under Dense Weak Signals}

Consider a dense signal regime in which the total Euclidean separation $\Delta^2 = \sum_{r=1}^d \delta_r^2$ diverges, yet no individual coordinate carries a non-vanishing signal-to-noise ratio. A canonical example is $\delta_r = c\, d^{-\alpha}$ with $0 < \alpha < 1/2$, for which $\Delta^2 = c^2 d^{1-2\alpha} \to \infty$ while $\max_{1 \le r \le d} |\delta_r| = c\, d^{-\alpha} \to 0$.

\begin{theorem}[Coordinate bottleneck of axis-aligned trees]\label{thm:axis_bottleneck}
Suppose $\bx_{ij} \sim \cN_d(\bmu_i, \bSigma)$ with diagonal covariance $\bSigma = \diag(\sigma_1^2, \dots, \sigma_d^2)$ ($\sigma_r > 0$), and let $T$ be \emph{any} axis-aligned binary decision tree trained on $\cD_n$ (regardless of the splitting criterion, pruning rule, or feature subsampling scheme). Let
\[
  \eta_d = \max_{1 \le r \le d} \frac{|\delta_r|}{\sigma_r}.
\]
Then, for every $d \ge 1$ and fixed $n = n_1 + n_2$, the balanced misclassification rate $\bar{e}_T = \frac{1}{2}(e_T(1) + e_T(2))$ satisfies
\begin{equation}\label{eq:bottleneck_bound}
  \bar{e}_T \ge \Phi\!\left(-\frac{\sqrt{n - 1}}{2}\,\eta_d\right),
\end{equation}
where $\Phi$ is the standard normal cumulative distribution function. Consequently, if $\eta_d \to 0$ as $d \to \infty$ (even when $\Delta^2 \to \infty$), then
\[
  \liminf_{d \to \infty} \bar{e}_T \ge \frac{1}{2}.
\]
\end{theorem}

\begin{proof}
\emph{Step 1: Bounding the number of active coordinates.}
Any binary tree $T$ built on $n$ training observations assigns each non-empty leaf to at least one training point; hence $T$ has at most $n$ non-empty leaves. By induction on the number of leaves, a rooted binary tree with $L$ leaves has exactly $L - 1$ internal split nodes. Therefore, $T$ performs at most $n - 1$ splits. Because each split in an axis-aligned tree depends on a single coordinate $x_r$, the entire prediction rule $T(\bx_0)$ depends on $\bx_0$ solely through a random coordinate subset $\cS_T \subset \{1, \dots, d\}$ of cardinality $|\cS_T| \le n - 1$, where $\cS_T$ is completely determined by the training data $\cD_n$ and the tree's internal randomness $\Theta$ (and is therefore independent of $\bx_0$).

\emph{Step 2: Lower-bounding the conditional misclassification rate via the Neyman--Pearson lemma.}
Condition on $(\cD_n, \Theta)$, which fixes the subset $S = \cS_T$ (of size $K = |S| \le n - 1$) and the deterministic measurable classification function $g_S: \R^K \to \{1, 2\}$ such that $T(\bx_0) = g_S(\bx_{0,S})$, where $\bx_{0,S} \in \R^K$ is the subvector of $\bx_0$ indexed by $S$. Under $\pi_i$, we have $\bx_{0,S} \sim \cN_K(\bmu_{i,S}, \bSigma_S)$ with $\bSigma_S = \diag(\sigma_r^2 : r \in S)$.

Let $p_1$ and $p_2$ be the probability densities of $\cN_K(\bmu_{1,S}, \bSigma_S)$ and $\cN_K(\bmu_{2,S}, \bSigma_S)$, respectively. For any measurable decision region $A = \{\boldsymbol{u} \in \R^K : g_S(\boldsymbol{u}) = 1\}$, the pointwise inequality $\mathbf{1}_{A^c} p_1 + \mathbf{1}_A p_2 \ge \min\{p_1, p_2\}$ yields
\begin{align*}
  \frac{1}{2}\bigl[\Prob_1(\bx_{0,S} \notin A) + \Prob_2(\bx_{0,S} \in A)\bigr]
  &= \frac{1}{2}\left[\int_{A^c} p_1(\boldsymbol{u})\,d\boldsymbol{u} + \int_{A} p_2(\boldsymbol{u})\,d\boldsymbol{u}\right] \\
  &\ge \frac{1}{2}\int_{\R^K} \min\{p_1(\boldsymbol{u}), p_2(\boldsymbol{u})\}\,d\boldsymbol{u}.
\end{align*}
Equality in the lower bound is attained by the Bayes-optimal likelihood-ratio rule $A^* = \{\boldsymbol{u} : p_1(\boldsymbol{u}) \ge p_2(\boldsymbol{u})\}$. Taking logarithms of the Gaussian densities with common covariance $\bSigma_S$ yields
\begin{align*}
  \log \frac{p_1(\boldsymbol{u})}{p_2(\boldsymbol{u})}
  &= -\frac{1}{2}(\boldsymbol{u} - \bmu_{1,S})^\top \bSigma_S^{-1}(\boldsymbol{u} - \bmu_{1,S})
     + \frac{1}{2}(\boldsymbol{u} - \bmu_{2,S})^\top \bSigma_S^{-1}(\boldsymbol{u} - \bmu_{2,S}) \\
  &= (\bmu_{1,S} - \bmu_{2,S})^\top \bSigma_S^{-1}\!\left(\boldsymbol{u} - \frac{\bmu_{1,S} + \bmu_{2,S}}{2}\right).
\end{align*}
Denote this linear discriminant by $L(\boldsymbol{u})$ and define the subset Mahalanobis norm
\[
  \Delta_S = \left\{(\bmu_{1,S} - \bmu_{2,S})^\top \bSigma_S^{-1} (\bmu_{1,S} - \bmu_{2,S})\right\}^{1/2}
  = \left(\sum_{r \in S} \frac{\delta_r^2}{\sigma_r^2}\right)^{1/2}.
\]
Under $\pi_1$, $\boldsymbol{u} - \frac{\bmu_{1,S}+\bmu_{2,S}}{2} \sim \cN_K\!\bigl(\frac{1}{2}(\bmu_{1,S}-\bmu_{2,S}), \bSigma_S\bigr)$, so $L(\bx_{0,S}) \sim \cN(\frac{1}{2}\Delta_S^2, \Delta_S^2)$. Thus
\[
  \Prob_1(L(\bx_{0,S}) < 0) = \Prob\!\left(\frac{L(\bx_{0,S}) - \frac{1}{2}\Delta_S^2}{\Delta_S} < -\frac{\Delta_S}{2}\right) = \Phi\!\left(-\frac{\Delta_S}{2}\right).
\]
By symmetry, under $\pi_2$, $L(\bx_{0,S}) \sim \cN(-\frac{1}{2}\Delta_S^2, \Delta_S^2)$, so $\Prob_2(L(\bx_{0,S}) \ge 0) = \Phi(-\Delta_S / 2)$. Therefore,
\[
  \frac{1}{2}\bigl[\Prob(T(\bx_0) = 2 \mid \bx_0 \in \pi_1, \cD_n, \Theta) + \Prob(T(\bx_0) = 1 \mid \bx_0 \in \pi_2, \cD_n, \Theta)\bigr] \ge \Phi\!\left(-\frac{\Delta_S}{2}\right).
\]

\emph{Step 3: Uniform bound and expectation over $(\cD_n, \Theta)$.}
Since $|S| \le n - 1$ and $|\delta_r|/\sigma_r \le \eta_d$ for every $r \in S$,
\[
  \Delta_S = \left(\sum_{r \in S} \frac{\delta_r^2}{\sigma_r^2}\right)^{1/2} \le \sqrt{(n - 1)\eta_d^2} = \sqrt{n - 1}\,\eta_d.
\]
Because $\Phi$ is strictly increasing, $-\Delta_S/2 \ge -\frac{\sqrt{n-1}}{2}\eta_d$ implies $\Phi(-\Delta_S/2) \ge \Phi(-\frac{\sqrt{n-1}}{2}\eta_d)$. Taking expectations over $(\cD_n, \Theta)$ on both sides yields~\eqref{eq:bottleneck_bound}. Finally, by continuity of $\Phi$ at $0$, $\eta_d \to 0$ implies $\Phi(-\frac{\sqrt{n-1}}{2}\eta_d) \to \Phi(0) = 1/2$.
\end{proof}

Although Theorem~\ref{thm:axis_bottleneck} bounds a single tree, it extends immediately to an entire ensemble of $B$ axis-aligned trees.

\begin{corollary}[Forest-wide coordinate bottleneck]\label{cor:forest_bottleneck}
Under the assumptions of Theorem~\ref{thm:axis_bottleneck}, let $\widehat{g}_{\mathrm{RF}}$ be any aggregation (e.g., majority vote or probability average) of $B$ axis-aligned decision trees $T_1, \dots, T_B$ trained on $\cD_n$. Then
\begin{equation}\label{eq:forest_bottleneck_bound}
  \bar{e}_{\mathrm{RF}} \ge \Phi\!\left(-\frac{\sqrt{\min\{B(n - 1),\, d\}}}{2}\,\eta_d\right).
\end{equation}
In particular, if $B$ is fixed (or grows with $d$ slowly enough that $\sqrt{B}\,\eta_d \to 0$), then $\liminf_{d \to \infty} \bar{e}_{\mathrm{RF}} \ge 1/2$.
\end{corollary}

\begin{proof}
Each tree $T_b$ depends on $\bx_0$ through at most $n - 1$ coordinates $\cS_{T_b}$, so the entire forest $\widehat{g}_{\mathrm{RF}}(\bx_0)$ depends on $\bx_0$ only through the union $\cS_{\mathrm{RF}} = \bigcup_{b=1}^B \cS_{T_b}$, which satisfies $|\cS_{\mathrm{RF}}| \le \min\{B(n - 1), d\}$. Conditioning on $(\cD_n, \Theta_1, \dots, \Theta_B)$ and applying Steps~2--3 of Theorem~\ref{thm:axis_bottleneck} to $S = \cS_{\mathrm{RF}}$ immediately yields~\eqref{eq:forest_bottleneck_bound}.
\end{proof}

\begin{remark}
Theorem~\ref{thm:axis_bottleneck} and Corollary~\ref{cor:forest_bottleneck} are \emph{information-theoretic}: even an oracle axis-aligned forest knowing $\bmu_1, \bmu_2, \bSigma$---or feature-weighted variants such as enriched random forests \citep{amaratunga2008enriched} and small-subspace forests \citep{xu2012classifying}---cannot achieve a balanced error rate below $1/2$ asymptotically whenever $\sqrt{B}\,\eta_d \to 0$. In contrast, as we prove in Section~\ref{sec:bcorf}, an oblique split aggregates all coordinates simultaneously and achieves $\bar{e} \to 0$ whenever $\Delta^2 / d^{1/2} \to \infty$ (e.g., $\delta_r \asymp d^{-1/8}$).
\end{remark}

\subsection{Spurious Perfect Separation under Greedy Gini Splitting}

Even when a sparse subset of strong signal coordinates exists, standard CART splitting fails in HDLSS whenever many noise coordinates are present. Recall that at the root node with $n_1$ class-$1$ points and $n_2$ class-$2$ points ($n = n_1 + n_2$), the root Gini impurity is $G_0 = \frac{2n_1 n_2}{n^2}$. For any split partitioning the root into a left child of size $n_L$ (with $n_{L1}$ class-$1$ points) and a right child of size $n_R = n - n_L$ (with $n_{R1} = n_1 - n_{L1}$ class-$1$ points), the Gini impurity reduction is
\begin{equation}\label{eq:gini_gain}
  \Delta G = G_0 - \left(\frac{n_L}{n}\cdot \frac{2n_{L1}(n_L - n_{L1})}{n_L^2} + \frac{n_R}{n}\cdot \frac{2n_{R1}(n_R - n_{R1})}{n_R^2}\right) \le G_0,
\end{equation}
with equality $\Delta G = G_0$ if and only if the split achieves \emph{perfect separation} (both child nodes are pure, containing points from only one class).

\begin{theorem}[Spurious perfect separation in CART/RF]\label{thm:spurious_split}
Suppose the coordinates of $\bx_{ij}$ are independent with continuous marginal distributions, and partition $\{1, \dots, d\} = \cS \cup \cN$, where $\cS$ is the set of signal coordinates ($s = |\cS|$) and $\cN$ is the set of noise coordinates ($d_0 = d - s$, on which $\pi_1$ and $\pi_2$ share the same marginal distribution). Consider a CART split at the root node over a uniformly sampled candidate set $\cM \subset \{1, \dots, d\}$ of size $m_{\mathrm{try}}$.
\begin{enumerate}
  \item For any fixed noise coordinate $r \in \cN$, the exact probability that coordinate $r$ perfectly separates $\cD_1$ and $\cD_2$ is
  \begin{equation}\label{eq:exact_sep_prob}
    p_n \coloneqq \Prob\bigl(\Delta G(r) = G_0\bigr) = \frac{2}{\binom{n}{n_1}}.
  \end{equation}
  \item Let $m_0 = |\cM \cap \cN|$ be the number of sampled noise coordinates. Conditional on $m_0$, the probability that at least one noise coordinate achieves the maximum possible Gini gain $G_0$ is
  \begin{equation}\label{eq:spurious_prob}
    \Prob\!\left(\max_{r \in \cM \cap \cN} \Delta G(r) = G_0 \,\Big|\, m_0\right) = 1 - (1 - p_n)^{m_0}.
  \end{equation}
  \item Suppose ties among maximal-gain splits are broken uniformly at random, $n_1, n_2$ are fixed, $m_{\mathrm{try}} \to \infty$, and $s / d \to 0$ as $d \to \infty$. Then with probability tending to $1$, the root split selects a pure-noise coordinate $r^* \in \cN$, terminates the tree at depth $1$ (a stump), and yields a tree whose conditional misclassification rates satisfy $e_T(1) + e_T(2) = 1$. Moreover, for a random forest of $B$ trees (with $B$ fixed as $d \to \infty$), if $s/d \to 0$ and $m_{\mathrm{try}} \to \infty$, then $\bar{e}_{\mathrm{RF}} \to 1/2$.
\end{enumerate}
\end{theorem}

\begin{proof}
\emph{Part 1.} Fix $r \in \cN$. Because $\pi_1$ and $\pi_2$ have the same continuous marginal distribution on coordinate $r$, the $n = n_1 + n_2$ scalar values $\{x_{11,r}, \dots, x_{1n_1,r}, x_{21,r}, \dots, x_{2n_2,r}\}$ are i.i.d.\ continuous random variables. Ties occur with probability zero, and by exchangeability all $n!$ strict orderings of these $n$ values are equally likely. Perfect separation on coordinate $r$ occurs if and only if either all $n_1$ values from $\pi_1$ are strictly smaller than all $n_2$ values from $\pi_2$, or all $n_1$ values from $\pi_1$ are strictly larger than all $n_2$ values from $\pi_2$. Each of these two disjoint configurations allows $n_1!$ internal permutations of the $\pi_1$ points and $n_2!$ internal permutations of the $\pi_2$ points, giving $2\, n_1!\, n_2!$ favorable orderings out of $n!$ total orderings. Hence
\[
  p_n = \frac{2\, n_1!\, n_2!}{n!} = \frac{2}{\binom{n}{n_1}}.
\]

\emph{Part 2.} Because the coordinates are mutually independent, the events $\{\Delta G(r) = G_0\}$ are independent across $r \in \cM \cap \cN$. Therefore,
\[
  \Prob\!\left(\max_{r \in \cM \cap \cN} \Delta G(r) < G_0 \,\Big|\, m_0\right)
  = \prod_{r \in \cM \cap \cN} \Prob\bigl(\Delta G(r) < G_0\bigr) = (1 - p_n)^{m_0},
\]
and taking the complement gives~\eqref{eq:spurious_prob}.

\emph{Part 3.} Let $N_{\mathrm{noise}} = \sum_{r \in \cM \cap \cN} \mathbf{1}\{\Delta G(r) = G_0\}$ and $N_{\mathrm{sig}} = \sum_{r \in \cM \cap \cS} \mathbf{1}\{\Delta G(r) = G_0\}$ denote the numbers of perfectly separating noise and signal coordinates in $\cM$, respectively. Because $\cM$ is drawn uniformly without replacement from $\{1, \dots, d\}$, $\E[|\cM \cap \cS|] = m_{\mathrm{try}} (s/d)$, while $\E[m_0] = m_{\mathrm{try}}(1 - s/d)$. Clearly $N_{\mathrm{sig}} \le |\cM \cap \cS|$. Conditional on $m_0$, $N_{\mathrm{noise}} \sim \mathrm{Binomial}(m_0, p_n)$, so $\E[N_{\mathrm{noise}} \mid m_0] = m_0 p_n$ and $\Var(N_{\mathrm{noise}} \mid m_0) = m_0 p_n (1 - p_n)$.

By Chebyshev's inequality, for any $\varepsilon \in (0, 1)$,
\[
  \Prob\!\left(N_{\mathrm{noise}} \le (1-\varepsilon) m_0 p_n \,\Big|\, m_0\right) \le \frac{m_0 p_n(1-p_n)}{\varepsilon^2 m_0^2 p_n^2} = \frac{1-p_n}{\varepsilon^2 m_0 p_n}.
\]
Since $s/d \to 0$ and $m_{\mathrm{try}} \to \infty$, Markov's inequality on $|\cM \cap \cS|$ shows that $|\cM \cap \cS| / m_{\mathrm{try}} \xrightarrow{p} 0$, so $m_0 / m_{\mathrm{try}} \xrightarrow{p} 1$ and $m_0 \xrightarrow{p} \infty$. Thus $N_{\mathrm{noise}} / (m_{\mathrm{try}} p_n) \xrightarrow{p} 1$ while $N_{\mathrm{sig}} / m_{\mathrm{try}} \le |\cM \cap \cS| / m_{\mathrm{try}} \xrightarrow{p} 0$. Since ties at $\Delta G = G_0$ are broken uniformly at random, the probability of choosing a noise coordinate conditional on $N_{\mathrm{noise}} \ge 1$ is
\[
  \frac{N_{\mathrm{noise}}}{N_{\mathrm{noise}} + N_{\mathrm{sig}}}
  = \frac{N_{\mathrm{noise}} / m_{\mathrm{try}}}{N_{\mathrm{noise}} / m_{\mathrm{try}} + N_{\mathrm{sig}} / m_{\mathrm{try}}} \xrightarrow{p} \frac{p_n}{p_n + 0} = 1.
\]
When a noise coordinate $r^* \in \cN$ with $\Delta G(r^*) = G_0$ is selected, both child nodes are completely pure, so the tree terminates immediately at depth $1$. Because $\bx_0$ is independent of $(\cD_n, \Theta)$ and $x_{0, r^*}$ has the exact same distribution under $\pi_1$ and $\pi_2$, the event $\{T(\bx_0) = 1\}$ has identical probability $q = \Prob(T(\bx_0) = 1 \mid \cD_n, \Theta)$ under both classes. Hence
\[
  \Prob(T(\bx_0) = 2 \mid \bx_0 \in \pi_1, r^* \in \cN) + \Prob(T(\bx_0) = 1 \mid \bx_0 \in \pi_2, r^* \in \cN) = (1 - q) + q = 1.
\]
Finally, for a forest of $B$ trees ($B$ fixed), a union bound implies that with probability tending to $1$ as $d \to \infty$, \emph{all} $B$ trees split exclusively on coordinates in $\cN$. On that event, the entire forest prediction $\widehat{g}_{\mathrm{RF}}(\bx_0)$ depends only on noise coordinates whose joint distribution is identical under $\pi_1$ and $\pi_2$, yielding $e_{\mathrm{RF}}(1) + e_{\mathrm{RF}}(2) \to 1$, i.e., $\bar{e}_{\mathrm{RF}} \to 1/2$.
\end{proof}

\begin{remark}
Even for a moderate sample size such as $n_1 = n_2 = 10$ ($n = 20$), we have $p_{20} = 2/\binom{20}{10} \approx 1.08 \times 10^{-5}$. For $n_1 = 5, n_2 = 5$, $p_{10} = 2/252 \approx 7.94 \times 10^{-3}$, so just $m_{\mathrm{try}} = 300$ noise coordinates already produce a spurious perfect split with probability $1 - (1 - 2/252)^{300} \approx 0.909$. When bootstrap resampling is used, duplicate training observations reduce the number of distinct points in each bootstrap sample to roughly $0.632 n$, making $\binom{n_{\mathrm{eff}}}{n_{1,\mathrm{eff}}}$ orders of magnitude smaller and accelerating spurious perfect separation even further.
\end{remark}

%% file: sections/04_oblique_rf.tex
\section{Oblique Random Forests and HDLSS Bias Amplification}\label{sec:orf}

To overcome the coordinate bottleneck established in Section~\ref{sec:axis}, oblique random forests (ORFs) replace single-coordinate splits $x_r \le t$ with linear-combination splits $\bw^\top \bx \le t$ \citep{breiman2001random,rodriguez2006rotation,menze2011oblique,rainforth2015canonical,blaser2016random,tomita2020sparse}. In this section, we analyze a canonical high-dimensional ORF constructed as a \emph{depth-$1$ mean-difference oblique decision stump ensemble} combining the random subspace method \citep{ho1998random} with stratified resampling. This architecture corresponds to a random-subspace ensemble of nearest-centroid distance-based discriminant analysis \citep{aoshima2011two,aoshima2014distance}, allowing us to isolate the exact HDLSS bias and its amplification under bootstrap resampling.

\subsection{Standard Oblique Random Forest Construction}

Let $B \ge 1$ be the number of trees. For each tree $b \in \{1, \dots, B\}$, we draw:
\begin{enumerate}
  \item A random feature subspace $S_b \subset \{1, \dots, d\}$ of size $q = \lfloor \gamma d \rfloor$ (uniformly without replacement, for a fixed fraction $\gamma \in (0, 1]$). For any vector $\bx \in \R^d$, let $\bx^{(S_b)} \in \R^q$ denote the subvector indexed by $S_b$, and let $\bSigma_{i, S_b} \in \R^{q \times q}$ denote the corresponding principal submatrix of $\bSigma_i$.
  \item Stratified resampling weights $\bw_i^{(b)} = (w_{i1}^{(b)}, \dots, w_{in_i}^{(b)})^\top$ satisfying $w_{ij}^{(b)} \ge 0$ and $\sum_{j=1}^{n_i} w_{ij}^{(b)} = 1$ for $i = 1, 2$. Under standard stratified bootstrap resampling, $w_{ij}^{(b)} = M_{ij}^{(b)} / n_i$, where $(M_{i1}^{(b)}, \dots, M_{in_i}^{(b)}) \sim \mathrm{Multinomial}(n_i; 1/n_i, \dots, 1/n_i)$. Under subsampling without replacement of size $m_i \in \{2, \dots, n_i\}$, $w_{ij}^{(b)} = 1/m_i$ for $m_i$ randomly chosen indices and $0$ otherwise.
\end{enumerate}

Define the resampled class means on subspace $S_b$ by
\[
  \bar{\bx}_{i,b}^{(S_b)} = \sum_{j=1}^{n_i} w_{ij}^{(b)} \bx_{ij}^{(S_b)} \qquad (i = 1, 2).
\]
The standard mean-difference oblique split scores a test point $\bx_0$ by
\begin{equation}\label{eq:orf_score}
  \widehat{f}_b(\bx_0) = \bigl(\bar{\bx}_{1,b}^{(S_b)} - \bar{\bx}_{2,b}^{(S_b)}\bigr)^\top \bx_0^{(S_b)}
  - \frac{1}{2}\left(\norm{\bar{\bx}_{1,b}^{(S_b)}}^2 - \norm{\bar{\bx}_{2,b}^{(S_b)}}^2\right),
\end{equation}
and assigns $\bx_0$ to class $1$ if $\widehat{f}_b(\bx_0) \ge 0$ and to class $2$ otherwise. Note that $\widehat{f}_b(\bx_0) \ge 0$ is equivalent to $\norm{\bx_0^{(S_b)} - \bar{\bx}_{1,b}^{(S_b)}}^2 \le \norm{\bx_0^{(S_b)} - \bar{\bx}_{2,b}^{(S_b)}}^2$. The forest aggregates the $B$ oblique tree votes by majority rule:
\[
  \widehat{g}_{\mathrm{ORF}}(\bx_0) =
  \begin{cases}
    1 & \text{if } \sum_{b=1}^B \sgn\bigl(\widehat{f}_b(\bx_0)\bigr) \ge 0, \\
    2 & \text{otherwise}.
  \end{cases}
\]

\subsection{Exact Resampling Bias and Bootstrap Amplification}

Define the weight-squared concentration factor for class $i$ in tree $b$:
\begin{equation}\label{eq:c_ib}
  c_{i,b} \coloneqq \sum_{j=1}^{n_i} \bigl(w_{ij}^{(b)}\bigr)^2.
\end{equation}
Notice that for full-sample means ($w_{ij}^{(b)} = 1/n_i$), $c_{i,b} = 1/n_i$; for subsampling without replacement of size $m_i$, $c_{i,b} = 1/m_i$. For bootstrap resampling, however, $c_{i,b}$ is strictly larger on average, as the following lemma establishes.

\begin{lemma}[Bootstrap bias amplification]\label{lem:bootstrap_inflation}
Let $(M_{i1}, \dots, M_{in_i}) \sim \mathrm{Multinomial}(n_i; 1/n_i, \dots, 1/n_i)$ and set $w_{ij} = M_{ij} / n_i$. Then the exact expectation of $c_i = \sum_{j=1}^{n_i} w_{ij}^2$ is
\begin{equation}\label{eq:boot_factor}
  \E[c_i] = \frac{2n_i - 1}{n_i^2} = \frac{1}{n_i}\left(2 - \frac{1}{n_i}\right).
\end{equation}
Moreover, for any deterministic resampling weights $\bw_i^{(b)}$ (or conditional on $\bw_i^{(b)}$ and $S_b$),
\begin{equation}\label{eq:mean_sq_exp}
  \E\!\left[\norm{\bar{\bx}_{i,b}^{(S_b)}}^2 \,\Big|\, \bw_i^{(b)}, S_b\right]
  = \norm{\bmu_{i, S_b}}^2 + c_{i,b}\tr(\bSigma_{i, S_b}).
\end{equation}
\end{lemma}

\begin{proof}
For each $j \in \{1, \dots, n_i\}$, the multiplicity $M_{ij}$ follows $\mathrm{Binomial}(n_i, 1/n_i)$, with mean $\E[M_{ij}] = 1$ and variance $\Var(M_{ij}) = 1 - 1/n_i$. Using the identity $\E[M_{ij}^2] = \Var(M_{ij}) + (\E[M_{ij}])^2$, we obtain
\[
  \E[M_{ij}^2] = \left(1 - \frac{1}{n_i}\right) + 1^2 = 2 - \frac{1}{n_i}.
\]
Summing over $j = 1, \dots, n_i$ and dividing by $n_i^2$ yields
\[
  \E[c_i] = \frac{1}{n_i^2} \sum_{j=1}^{n_i} \E[M_{ij}^2] = \frac{1}{n_i^2} \cdot n_i \left(2 - \frac{1}{n_i}\right) = \frac{2n_i - 1}{n_i^2},
\]
which proves~\eqref{eq:boot_factor}.

Next, to prove~\eqref{eq:mean_sq_exp}, write $\bx_{ij}^{(S_b)} = \bmu_{i,S_b} + \beps_{ij}^{(S_b)}$, where $\beps_{ij}^{(S_b)}$ are independent across $j$ with $\E[\beps_{ij}^{(S_b)}] = \boldsymbol{0}$ and $\Cov(\beps_{ij}^{(S_b)}) = \bSigma_{i, S_b}$. Because $\sum_{j=1}^{n_i} w_{ij}^{(b)} = 1$, we have
\[
  \bar{\bx}_{i,b}^{(S_b)} = \bmu_{i,S_b} + \sum_{j=1}^{n_i} w_{ij}^{(b)} \beps_{ij}^{(S_b)}.
\]
Expanding the squared Euclidean norm gives
\[
  \norm{\bar{\bx}_{i,b}^{(S_b)}}^2
  = \norm{\bmu_{i,S_b}}^2
  + 2\sum_{j=1}^{n_i} w_{ij}^{(b)} \bmu_{i,S_b}^\top \beps_{ij}^{(S_b)}
  + \sum_{j=1}^{n_i} \sum_{k=1}^{n_i} w_{ij}^{(b)} w_{ik}^{(b)} \bigl(\beps_{ij}^{(S_b)}\bigr)^\top \beps_{ik}^{(S_b)}.
\]
Taking conditional expectations given $(\bw_i^{(b)}, S_b)$, the linear term vanishes since $\E[\beps_{ij}^{(S_b)}] = \boldsymbol{0}$, and all cross-terms ($j \neq k$) vanish by independence of $\beps_{ij}^{(S_b)}$ and $\beps_{ik}^{(S_b)}$. For the diagonal terms ($j = k$), Lemma~\ref{lem:quad_moments}(1) gives $\E[\|\beps_{ij}^{(S_b)}\|^2] = \tr(\bSigma_{i, S_b})$. Therefore,
\[
  \E\!\left[\norm{\bar{\bx}_{i,b}^{(S_b)}}^2 \,\Big|\, \bw_i^{(b)}, S_b\right]
  = \norm{\bmu_{i,S_b}}^2 + \left(\sum_{j=1}^{n_i} \bigl(w_{ij}^{(b)}\bigr)^2\right)\tr(\bSigma_{i, S_b})
  = \norm{\bmu_{i,S_b}}^2 + c_{i,b}\tr(\bSigma_{i, S_b}). \qedhere
\]
\end{proof}

Lemma~\ref{lem:bootstrap_inflation} immediately reveals the exact bias of the standard oblique score~\eqref{eq:orf_score}. Since $\bx_0$ is independent of $\cD_n$, conditioning on $(\bw_1^{(b)}, \bw_2^{(b)}, S_b)$ and taking expectations over $\cD_n$ and $\bx_0 \in \pi_1$ yields
\begin{align*}
  \E\!\left[\widehat{f}_b(\bx_0) \,\Big|\, \bx_0 \in \pi_1, \Theta_b\right]
  &= (\bmu_{1,S_b} - \bmu_{2,S_b})^\top \bmu_{1,S_b}
     - \frac{1}{2}\bigl(\norm{\bmu_{1,S_b}}^2 - \norm{\bmu_{2,S_b}}^2\bigr) \\
  &\quad - \frac{1}{2}\Bigl(c_{1,b}\tr(\bSigma_{1,S_b}) - c_{2,b}\tr(\bSigma_{2,S_b})\Bigr) \\
  &= \frac{1}{2}\norm{\bmu_{1,S_b} - \bmu_{2,S_b}}^2
     - \frac{1}{2}\Bigl(c_{1,b}\tr(\bSigma_{1,S_b}) - c_{2,b}\tr(\bSigma_{2,S_b})\Bigr).
\end{align*}
Analogously, for $\bx_0 \in \pi_2$,
\[
  \E\!\left[\widehat{f}_b(\bx_0) \,\Big|\, \bx_0 \in \pi_2, \Theta_b\right]
  = -\frac{1}{2}\norm{\bmu_{1,S_b} - \bmu_{2,S_b}}^2
    - \frac{1}{2}\Bigl(c_{1,b}\tr(\bSigma_{1,S_b}) - c_{2,b}\tr(\bSigma_{2,S_b})\Bigr).
\]
Notice that the bias term $-\frac{1}{2}(c_{1,b}\tr(\bSigma_{1,S_b}) - c_{2,b}\tr(\bSigma_{2,S_b}))$ shifts \emph{both} class expectations in the same direction. Whenever $\tr(\bSigma_1) \asymp d$ and $\tr(\bSigma_2) \asymp d$ grow faster than $\Delta^2$ (for example, $\Delta^2 \asymp d^{3/4}$), this bias overwhelms the signal $\frac{1}{2}\Delta_{S_b}^2$ whenever $c_{1,b}\tr(\bSigma_{1,S_b}) \neq c_{2,b}\tr(\bSigma_{2,S_b})$.

To state the asymptotic collapse theorem cleanly, we assume a mild coordinate-homogeneity condition ensuring that a random subspace $S_b$ of size $q = \lfloor \gamma d \rfloor$ captures a proportional share of the signal and trace.

\begin{assumption}[Subspace proportionality]\label{ass:subspace}
Let $\gamma \in (0, 1]$ be fixed and $q = \lfloor \gamma d \rfloor$. As $d \to \infty$,
\[
  \frac{\max_{1 \le r \le d} \delta_r^2}{\Delta^2} \to 0, \qquad
  \frac{\max_{1 \le r \le d} (\bSigma_i)_{rr}}{\tr(\bSigma_i)} \to 0 \qquad (i = 1, 2).
\]
\end{assumption}

Under Assumption~\ref{ass:subspace}, Lemma~\ref{lem:subspace_conc} below guarantees that
\[
  \frac{\Delta_{S_b}^2}{\gamma \Delta^2} \xrightarrow{p} 1
  \qquad \text{and} \qquad
  \frac{\tr(\bSigma_{i, S_b})}{\gamma \tr(\bSigma_i)} \xrightarrow{p} 1
  \qquad (i = 1, 2).
\]

\begin{lemma}[Concentration of random feature subspaces]\label{lem:subspace_conc}
Let $a_1, \dots, a_d \ge 0$ satisfy $A_d = \sum_{r=1}^d a_r > 0$ and $\max_{1 \le r \le d} a_r / A_d \to 0$ as $d \to \infty$. Let $S \subset \{1, \dots, d\}$ be drawn uniformly without replacement of size $q = \lfloor \gamma d \rfloor$ with fixed $\gamma \in (0, 1]$, and set $A_S = \sum_{r \in S} a_r$. Then
\[
  \E[A_S] = \frac{q}{d} A_d, \qquad
  \Var(A_S) \le \frac{q}{d}\left(1 - \frac{q}{d}\right) A_d \max_{1 \le r \le d} a_r,
\]
and hence $A_S / (\gamma A_d) \xrightarrow{p} 1$ as $d \to \infty$.
\end{lemma}

\begin{proof}
Write $A_S = \sum_{r=1}^d I_r a_r$, where $I_r = \mathbf{1}\{r \in S\}$. By symmetry, $\Prob(I_r = 1) = q/d$, so $\E[A_S] = (q/d)A_d$. For $r \neq s$, $\Prob(I_r = 1, I_s = 1) = \frac{q(q-1)}{d(d-1)}$, so
\[
  \Var(I_r) = \frac{q}{d}\left(1 - \frac{q}{d}\right), \qquad
  \Cov(I_r, I_s) = \frac{q(q-1)}{d(d-1)} - \frac{q^2}{d^2} = -\frac{q(d-q)}{d^2(d-1)} < 0.
\]
Because $a_r a_s \ge 0$ and $\Cov(I_r, I_s) < 0$ for all $r \neq s$, dropping the negative covariance terms yields
\[
  \Var(A_S) = \sum_{r=1}^d a_r^2 \Var(I_r) + \sum_{r \neq s} a_r a_s \Cov(I_r, I_s)
  \le \frac{q}{d}\left(1 - \frac{q}{d}\right) \sum_{r=1}^d a_r^2
  \le \frac{q}{d}\left(1 - \frac{q}{d}\right) A_d \max_{1 \le r \le d} a_r.
\]
By Chebyshev's inequality, for any $\varepsilon > 0$,
\[
  \Prob\!\left(\abs{\frac{A_S}{(q/d)A_d} - 1} \ge \varepsilon\right)
  \le \frac{\Var(A_S)}{\varepsilon^2 (q/d)^2 A_d^2}
  \le \frac{1 - q/d}{\varepsilon^2 (q/d)} \cdot \frac{\max_r a_r}{A_d} \to 0.
\]
Since $q/d = \lfloor \gamma d \rfloor / d \to \gamma$, it follows that $A_S / (\gamma A_d) \xrightarrow{p} 1$.
\end{proof}

\begin{theorem}[Asymptotic collapse of standard ORF under HDLSS bias]\label{thm:orf_failure}
Suppose Assumptions~\ref{ass:moment}--\ref{ass:subspace} hold and consider the standard oblique random forest $\widehat{g}_{\mathrm{ORF}}$ with fixed $B \ge 1$ and deterministic subsampling weights $c_{1,b} = 1/m_1$, $c_{2,b} = 1/m_2$ (with $2 \le m_i \le n_i$). Define the bias-to-signal ratio
\[
  \beta_d \coloneqq \frac{m_1^{-1}\tr(\bSigma_1) - m_2^{-1}\tr(\bSigma_2)}{\Delta^2}.
\]
\begin{enumerate}
  \item If $\liminf_{d \to \infty} \beta_d > 1$, then $e_{\mathrm{ORF}}(1) \to 1$ and $e_{\mathrm{ORF}}(2) \to 0$ as $d \to \infty$.
  \item If $\limsup_{d \to \infty} \beta_d < -1$, then $e_{\mathrm{ORF}}(1) \to 0$ and $e_{\mathrm{ORF}}(2) \to 1$ as $d \to \infty$.
  \item If $\limsup_{d \to \infty} |\beta_d| < 1$, then $e_{\mathrm{ORF}}(1) \to 0$ and $e_{\mathrm{ORF}}(2) \to 0$ as $d \to \infty$.
\end{enumerate}
\end{theorem}

\begin{proof}
We establish the variance bound for $\widehat{f}_b(\bx_0)$ conditional on $\Theta_b = (\bw_1^{(b)}, \bw_2^{(b)}, S_b)$ and $\bx_0 \in \pi_1$; the case $\bx_0 \in \pi_2$ is completely analogous. Write $\bar{\beps}_{i,b} = \bar{\bx}_{i,b}^{(S_b)} - \bmu_{i,S_b}$ and $\beps_0 = \bx_0^{(S_b)} - \bmu_{1,S_b}$, and denote $\boldsymbol{\delta}_{S_b} = \bmu_{1,S_b} - \bmu_{2,S_b}$. Expanding~\eqref{eq:orf_score} around the population means gives
\begin{align}
  \widehat{f}_b(\bx_0) - \E[\widehat{f}_b(\bx_0) \mid \bx_0 \in \pi_1, \Theta_b]
  &= \boldsymbol{\delta}_{S_b}^\top \beps_0
   + (\bar{\beps}_{1,b} - \bar{\beps}_{2,b})^\top \beps_0
   - \boldsymbol{\delta}_{S_b}^\top \bar{\beps}_{2,b} \nonumber \\
  &\quad - \frac{1}{2}\Bigl(\norm{\bar{\beps}_{1,b}}^2 - c_{1,b}\tr(\bSigma_{1,S_b})\Bigr)
   + \frac{1}{2}\Bigl(\norm{\bar{\beps}_{2,b}}^2 - c_{2,b}\tr(\bSigma_{2,S_b})\Bigr). \label{eq:orf_centered}
\end{align}
Indeed, substituting $\bx_0^{(S_b)} = \bmu_{1,S_b} + \beps_0$ and $\bar{\bx}_{i,b}^{(S_b)} = \bmu_{i,S_b} + \bar{\beps}_{i,b}$ into~\eqref{eq:orf_score} yields
\begin{align*}
  \widehat{f}_b(\bx_0)
  &= (\boldsymbol{\delta}_{S_b} + \bar{\beps}_{1,b} - \bar{\beps}_{2,b})^\top (\bmu_{1,S_b} + \beps_0)
   - \frac{1}{2}\Bigl(\norm{\bmu_{1,S_b}}^2 + 2\bmu_{1,S_b}^\top \bar{\beps}_{1,b} + \norm{\bar{\beps}_{1,b}}^2\Bigr) \\
  &\quad + \frac{1}{2}\Bigl(\norm{\bmu_{2,S_b}}^2 + 2\bmu_{2,S_b}^\top \bar{\beps}_{2,b} + \norm{\bar{\beps}_{2,b}}^2\Bigr).
\end{align*}
Collecting the deterministic terms yields $\frac{1}{2}\norm{\boldsymbol{\delta}_{S_b}}^2$. Collecting the terms linear in $\bar{\beps}_{1,b}$ yields $\bmu_{1,S_b}^\top \bar{\beps}_{1,b} - \bmu_{1,S_b}^\top \bar{\beps}_{1,b} = 0$. Collecting the terms linear in $\bar{\beps}_{2,b}$ yields $-\bmu_{1,S_b}^\top \bar{\beps}_{2,b} + \bmu_{2,S_b}^\top \bar{\beps}_{2,b} = -\boldsymbol{\delta}_{S_b}^\top \bar{\beps}_{2,b}$. Subtracting the conditional mean leaves exactly~\eqref{eq:orf_centered}.

Now we bound the variance of each of the five zero-mean terms in~\eqref{eq:orf_centered} using $\Var(\sum_{k=1}^5 U_k) \le 5 \sum_{k=1}^5 \Var(U_k)$ and Lemma~\ref{lem:quad_moments}. Note that $\Cov(\bar{\beps}_{i,b} \mid \Theta_b) = c_{i,b}\bSigma_{i,S_b}$ and $\tr(\bSigma_{i,S_b}^2) \le \tr(\bSigma_i^2)$ (directly because $\tr(\bSigma_{i,S_b}^2) = \sum_{r,s \in S_b} (\bSigma_i)_{rs}^2 \le \sum_{r,s=1}^d (\bSigma_i)_{rs}^2 = \tr(\bSigma_i^2)$). Thus:
\begin{enumerate}
  \item $\Var(\boldsymbol{\delta}_{S_b}^\top \beps_0 \mid \Theta_b) = \boldsymbol{\delta}_{S_b}^\top \bSigma_{1,S_b} \boldsymbol{\delta}_{S_b} \le \tr(\bSigma_1^2)^{1/2}\Delta^2$.
  \item $\Var(\boldsymbol{\delta}_{S_b}^\top \bar{\beps}_{2,b} \mid \Theta_b) = c_{2,b}\boldsymbol{\delta}_{S_b}^\top \bSigma_{2,S_b} \boldsymbol{\delta}_{S_b} \le c_{2,b}\tr(\bSigma_2^2)^{1/2}\Delta^2$.
  \item Since $\beps_0$ is independent of $(\bar{\beps}_{1,b}, \bar{\beps}_{2,b})$, Lemma~\ref{lem:quad_moments}(1) gives
  \begin{align*}
    \Var\bigl((\bar{\beps}_{1,b} - \bar{\beps}_{2,b})^\top \beps_0 \,\big|\, \Theta_b\bigr)
    &= \tr\bigl((c_{1,b}\bSigma_{1,S_b} + c_{2,b}\bSigma_{2,S_b})\bSigma_{1,S_b}\bigr) \\
    &\le c_{1,b}\tr(\bSigma_1^2) + c_{2,b}\tr(\bSigma_1^2)^{1/2}\tr(\bSigma_2^2)^{1/2},
  \end{align*}
  where we used the Cauchy--Schwarz inequality for the Frobenius inner product, $\tr(\bSigma_2 \bSigma_1) \le \tr(\bSigma_1^2)^{1/2}\tr(\bSigma_2^2)^{1/2}$.
  \item For $\norm{\bar{\beps}_{i,b}}^2 = \sum_{j,k} w_{ij}^{(b)} w_{ik}^{(b)} (\beps_{ij}^{(S_b)})^\top \beps_{ik}^{(S_b)}$, separating $j = k$ and $j \neq k$ and applying Lemma~\ref{lem:quad_moments}(1)--(2) yields
  \[
    \Var\!\left(\norm{\bar{\beps}_{i,b}}^2 \,\Big|\, \Theta_b\right)
    \le \sum_{j=1}^{n_i} \bigl(w_{ij}^{(b)}\bigr)^4 (M_4 + 2)\tr(\bSigma_{i,S_b}^2)
      + 2\sum_{j \neq k} \bigl(w_{ij}^{(b)} w_{ik}^{(b)}\bigr)^2 \tr(\bSigma_{i,S_b}^2)
    \le (M_4 + 2) c_{i,b}^2 \tr(\bSigma_i^2),
  \]
  because $\sum_j (w_{ij}^{(b)})^4 + \sum_{j \neq k} (w_{ij}^{(b)})^2 (w_{ik}^{(b)})^2 = \bigl(\sum_j (w_{ij}^{(b)})^2\bigr)^2 = c_{i,b}^2$.
\end{enumerate}

Dividing every variance term by $\Delta^4$ and invoking Assumption~\ref{ass:nsse} ($\tr(\bSigma_i^2)/\Delta^4 \to 0$) immediately yields
\[
  \frac{\Var(\widehat{f}_b(\bx_0) \mid \bx_0 \in \pi_1, \Theta_b)}{\Delta^4} \to 0 \qquad \text{uniformly in } S_b.
\]
Hence, by Chebyshev's inequality,
\[
  \frac{\widehat{f}_b(\bx_0) - \E[\widehat{f}_b(\bx_0) \mid \bx_0 \in \pi_1, \Theta_b]}{\Delta^2} \xrightarrow{p} 0.
\]
Meanwhile, by Lemma~\ref{lem:subspace_conc} under Assumption~\ref{ass:subspace},
\[
  \frac{\E[\widehat{f}_b(\bx_0) \mid \bx_0 \in \pi_1, \Theta_b]}{\gamma \Delta^2}
  = \frac{1}{2}\left(\frac{\Delta_{S_b}^2}{\gamma \Delta^2} - \frac{m_1^{-1}\tr(\bSigma_{1,S_b}) - m_2^{-1}\tr(\bSigma_{2,S_b})}{\gamma \Delta^2}\right)
  = \frac{1 - \beta_d}{2} + o_p(1),
\]
and analogously for $\bx_0 \in \pi_2$, $\E[\widehat{f}_b(\bx_0) \mid \bx_0 \in \pi_2, \Theta_b] / (\gamma \Delta^2) = \frac{-1 - \beta_d}{2} + o_p(1)$.
\begin{itemize}
  \item If $\liminf \beta_d > 1$, then $\frac{1-\beta_d}{2} < -\varepsilon < 0$ and $\frac{-1-\beta_d}{2} < -1 < 0$ for large $d$, so $\Prob(\widehat{f}_b(\bx_0) < 0 \mid \bx_0 \in \pi_1) \to 1$ and $\Prob(\widehat{f}_b(\bx_0) < 0 \mid \bx_0 \in \pi_2) \to 1$ for every tree $b = 1, \dots, B$. A union bound over the $B$ trees gives $e_{\mathrm{ORF}}(1) \to 1$ and $e_{\mathrm{ORF}}(2) \to 0$.
  \item The cases $\limsup \beta_d < -1$ and $\limsup |\beta_d| < 1$ follow identically by comparing the signs of $(1-\beta_d)/2$ and $(-1-\beta_d)/2$. \qedhere
\end{itemize}
\end{proof}

%% file: sections/05_bias_corrected_orf.tex
\section{Bias-Corrected Oblique Random Forest and Spiked-Model Theory}\label{sec:bcorf}

Theorem~\ref{thm:orf_failure} demonstrates that standard oblique splits break down whenever the trace-imbalance term $|m_1^{-1}\tr(\bSigma_1) - m_2^{-1}\tr(\bSigma_2)|$ exceeds $\Delta^2$. Guided by the bias-correction methodology developed for HDLSS distance classifiers and support vector machines \citep{aoshima2011two,aoshima2014distance,nakayama2017support,nakayama2020bias}, we now construct a bias-corrected oblique random forest (BC-ORF) and establish its asymptotic properties under both NSSE and SSE covariance structures.

\subsection{Construction of BC-ORF}

For each class $i \in \{1, 2\}$ and any feature subspace $S_b \subset \{1, \dots, d\}$, let $\bar{\bx}_i^{(S_b)} = n_i^{-1}\sum_{j=1}^{n_i} \bx_{ij}^{(S_b)}$ be the full-class sample mean on $S_b$, and define the unbiased trace estimator
\begin{equation}\label{eq:tr_hat}
  \widehat{\tr}(\bSigma_{i, S_b})
  = \frac{1}{n_i - 1} \sum_{j=1}^{n_i} \norm{\bx_{ij}^{(S_b)} - \bar{\bx}_i^{(S_b)}}^2.
\end{equation}
Given resampling weights $\bw_i^{(b)}$ with concentration factor $c_{i,b} = \sum_{j=1}^{n_i} (w_{ij}^{(b)})^2$ (in particular, $c_{i,b} = 1/m_i$ for subsampling without replacement of size $m_i$), we define the \emph{bias-corrected oblique split score} for tree $b$ as
\begin{equation}\label{eq:bcorf_score}
  \widetilde{f}_b(\bx_0)
  = \bigl(\bar{\bx}_{1,b}^{(S_b)} - \bar{\bx}_{2,b}^{(S_b)}\bigr)^\top \bx_0^{(S_b)}
  - \frac{1}{2}\left(\norm{\bar{\bx}_{1,b}^{(S_b)}}^2 - \norm{\bar{\bx}_{2,b}^{(S_b)}}^2\right)
  + \frac{1}{2}\Bigl(c_{1,b}\widehat{\tr}(\bSigma_{1, S_b}) - c_{2,b}\widehat{\tr}(\bSigma_{2, S_b})\Bigr).
\end{equation}
Each tree predicts $\sgn(\widetilde{f}_b(\bx_0))$, and the BC-ORF classifier aggregates the $B$ trees by majority vote:
\begin{equation}\label{eq:bcorf_rule}
  \widehat{g}_{\mathrm{BC\text{-}ORF}}(\bx_0) =
  \begin{cases}
    1 & \text{if } \sum_{b=1}^B \sgn\bigl(\widetilde{f}_b(\bx_0)\bigr) \ge 0, \\
    2 & \text{otherwise}.
  \end{cases}
\end{equation}

\subsection{Exact Unbiasedness and Consistency under NSSE Models}

We first verify the finite-sample mean and variance of the trace estimator~\eqref{eq:tr_hat}.

\begin{proposition}[Unbiasedness and variance of the trace estimator]\label{prop:tr_est}
Under Assumption~\ref{ass:moment}, for every $n_i \ge 2$ and every subset $S_b \subset \{1, \dots, d\}$,
\begin{equation}\label{eq:tr_est_props}
  \E\!\left[\widehat{\tr}(\bSigma_{i, S_b}) \,\Big|\, S_b\right] = \tr(\bSigma_{i, S_b}), \qquad
  \Var\!\left(\widehat{\tr}(\bSigma_{i, S_b}) \,\Big|\, S_b\right) \le \frac{4(M_4 + 2)}{n_i - 1}\tr(\bSigma_i^2).
\end{equation}
Consequently, for any resampling weights $\bw_1^{(b)}, \bw_2^{(b)}$, the BC-ORF split score~\eqref{eq:bcorf_score} is exactly unbiased in finite samples:
\begin{equation}\label{eq:bcorf_unbiased}
  \E\!\left[\widetilde{f}_b(\bx_0) \,\Big|\, \bx_0 \in \pi_1, \Theta_b\right] = \frac{1}{2}\Delta_{S_b}^2, \qquad
  \E\!\left[\widetilde{f}_b(\bx_0) \,\Big|\, \bx_0 \in \pi_2, \Theta_b\right] = -\frac{1}{2}\Delta_{S_b}^2.
\end{equation}
\end{proposition}

\begin{proof}
Fix $S_b$ and drop the superscript $(S_b)$ and class index $i$ for readability, writing $\bx_j = \bmu + \beps_j$ ($j = 1, \dots, n$) with $\Cov(\beps_j) = \bSigma_{S_b}$. Notice that $\bx_j - \bar{\bx} = \beps_j - \bar{\beps}$, so the mean vector $\bmu$ cancels identically. Expanding around $\bar{\beps}$ gives
\begin{equation}\label{eq:tr_decomp}
  \sum_{j=1}^n \norm{\beps_j - \bar{\beps}}^2
  = \sum_{j=1}^n \norm{\beps_j}^2 - n\norm{\bar{\beps}}^2
  = \left(1 - \frac{1}{n}\right)\sum_{j=1}^n \norm{\beps_j}^2 - \frac{1}{n}\sum_{j \neq k} \beps_j^\top \beps_k.
\end{equation}
Dividing by $n - 1$ and noting that $(1 - 1/n)/(n - 1) = 1/n$, we obtain
\begin{equation}\label{eq:tr_ustats}
  \widehat{\tr}(\bSigma_{S_b})
  = \frac{1}{n}\sum_{j=1}^n \norm{\beps_j}^2 - \frac{1}{n(n-1)}\sum_{j \neq k} \beps_j^\top \beps_k.
\end{equation}
Taking expectations in~\eqref{eq:tr_ustats}, all cross-terms ($j \neq k$) have mean zero by independence of $\beps_j$ and $\beps_k$, while $\E[\norm{\beps_j}^2] = \tr(\bSigma_{S_b})$ by Lemma~\ref{lem:quad_moments}(1). Thus $\E[\widehat{\tr}(\bSigma_{S_b})] = \tr(\bSigma_{S_b})$.

For the variance, denote the two sums in~\eqref{eq:tr_ustats} by $U_1 = \frac{1}{n}\sum_{j=1}^n \norm{\beps_j}^2$ and $U_2 = \frac{1}{n(n-1)}\sum_{j \neq k} \beps_j^\top \beps_k$. By $\Var(U_1 - U_2) \le 2\Var(U_1) + 2\Var(U_2)$:
\begin{itemize}
  \item By independence of $\beps_1, \dots, \beps_n$ and Lemma~\ref{lem:quad_moments}(2),
  \[
    \Var(U_1) = \frac{1}{n^2}\sum_{j=1}^n \Var\!\left(\norm{\beps_j}^2\right)
    \le \frac{M_4 + 2}{n}\tr(\bSigma_{S_b}^2).
  \]
  \item For $U_2$, write $U_2 = \frac{2}{n(n-1)} \sum_{1 \le j < k \le n} \beps_j^\top \beps_k$. The $\binom{n}{2}$ pairs $\beps_j^\top \beps_k$ ($j < k$) are pairwise uncorrelated: if $\{j, k\} \neq \{j', k'\}$, at least one index appears only once, and because $\E[\beps_\ell] = \boldsymbol{0}$ and the vectors are independent, $\E[(\beps_j^\top \beps_k)(\beps_{j'}^\top \beps_{k'})] = 0$. Using Lemma~\ref{lem:quad_moments}(1), each pair has variance $\E[(\beps_j^\top \beps_k)^2] = \tr(\bSigma_{S_b}^2)$. Hence
  \[
    \Var(U_2) = \frac{4}{n^2(n-1)^2} \cdot \frac{n(n-1)}{2}\tr(\bSigma_{S_b}^2) = \frac{2}{n(n-1)}\tr(\bSigma_{S_b}^2).
  \]
\end{itemize}
Combining both bounds and using $\frac{1}{n} \le \frac{1}{n-1}$, $\frac{2}{n(n-1)} \le \frac{1}{n-1}$ (for $n \ge 2$), and $\tr(\bSigma_{S_b}^2) \le \tr(\bSigma^2)$, we obtain
\[
  \Var\!\left(\widehat{\tr}(\bSigma_{S_b})\right)
  \le \left(\frac{2(M_4 + 2)}{n} + \frac{4}{n(n-1)}\right)\tr(\bSigma_{S_b}^2)
  \le \frac{4(M_4 + 2)}{n - 1}\tr(\bSigma^2),
\]
establishing~\eqref{eq:tr_est_props}. Finally, substituting~\eqref{eq:tr_est_props} and Lemma~\ref{lem:bootstrap_inflation} into~\eqref{eq:bcorf_score} cancels $\frac{1}{2}(c_{1,b}\tr(\bSigma_{1,S_b}) - c_{2,b}\tr(\bSigma_{2,S_b}))$ identically, proving~\eqref{eq:bcorf_unbiased}.
\end{proof}

\begin{remark}[Full-sample vs.\ within-subsample trace estimation]\label{rem:trace_mode}
Equation~\eqref{eq:tr_hat} uses all $n_i$ training observations to minimize the estimation variance of $\widehat{\tr}(\bSigma_{i, S_b})$ in small samples. Alternatively, under subsampling without replacement ($m_i \ge 2$), each tree $b$ can compute its own \emph{self-contained} unbiased trace estimator solely from its $m_i$ subsampled points, $\widehat{\tr}_b(\bSigma_{i, S_b}) = (m_i - 1)^{-1}\sum_{j \in I_{i,b}} \|\bx_{ij}^{(S_b)} - \bar{\bx}_{i,b}^{(S_b)}\|^2$. Proposition~\ref{prop:tr_est} (with $n_i$ replaced by $m_i$) and Theorem~\ref{thm:bcorf_consistency} below remain valid without modification. While full-sample trace estimation achieves slightly smaller variance on clean data, within-subsample trace estimation prevents an outlier in the training set from contaminating trees that exclude it, yielding dramatic robustness gains under majority voting (Section~\ref{sec:numerical}, Experiment~4).
\end{remark}

We now state our main consistency theorem for BC-ORF under NSSE models.

\begin{theorem}[Asymptotic consistency of BC-ORF]\label{thm:bcorf_consistency}
Suppose Assumptions~\ref{ass:moment}--\ref{ass:subspace} hold, and let $n_1 \ge 2$, $n_2 \ge 2$, $B \ge 1$, and $\gamma \in (0, 1]$ be fixed. Consider the BC-ORF classifier~\eqref{eq:bcorf_rule} constructed with either subsampling without replacement ($2 \le m_i \le n_i$) or stratified bootstrap resampling. Then, regardless of class imbalance ($n_1 \neq n_2$) or heteroscedasticity ($\tr(\bSigma_1) \neq \tr(\bSigma_2)$),
\[
  e_{\mathrm{BC\text{-}ORF}}(1) \to 0 \qquad \text{and} \qquad e_{\mathrm{BC\text{-}ORF}}(2) \to 0 \qquad \text{as } d \to \infty.
\]
\end{theorem}

\begin{proof}
We prove $e_{\mathrm{BC\text{-}ORF}}(1) \to 0$; the proof for $e_{\mathrm{BC\text{-}ORF}}(2) \to 0$ is identical by swapping the indices $1$ and $2$.

Fix any tree $b \in \{1, \dots, B\}$ and condition on $\Theta_b = (\bw_1^{(b)}, \bw_2^{(b)}, S_b)$. Notice that $c_{i,b} = \sum_{j=1}^{n_i} (w_{ij}^{(b)})^2 \le \bigl(\sum_{j=1}^{n_i} w_{ij}^{(b)}\bigr)^2 = 1$ always holds deterministically. By~\eqref{eq:bcorf_score} and~\eqref{eq:bcorf_unbiased}, we decompose the centered BC-ORF score as
\begin{align*}
  \widetilde{f}_b(\bx_0) - \frac{1}{2}\Delta_{S_b}^2
  &= \Bigl(\widehat{f}_b(\bx_0) - \E[\widehat{f}_b(\bx_0) \mid \bx_0 \in \pi_1, \Theta_b]\Bigr) \\
  &\quad + \frac{c_{1,b}}{2}\Bigl(\widehat{\tr}(\bSigma_{1,S_b}) - \tr(\bSigma_{1,S_b})\Bigr)
   - \frac{c_{2,b}}{2}\Bigl(\widehat{\tr}(\bSigma_{2,S_b}) - \tr(\bSigma_{2,S_b})\Bigr).
\end{align*}
Using $\Var(A + B + C) \le 3\bigl(\Var(A) + \Var(B) + \Var(C)\bigr)$ together with the variance bound derived in the proof of Theorem~\ref{thm:orf_failure} and Proposition~\ref{prop:tr_est}, we obtain
\begin{align*}
  \Var\!\left(\widetilde{f}_b(\bx_0) \,\Big|\, \bx_0 \in \pi_1, \Theta_b\right)
  &\le 3\,\Var\!\left(\widehat{f}_b(\bx_0) \,\Big|\, \bx_0 \in \pi_1, \Theta_b\right)
     + \frac{3c_{1,b}^2}{4}\,\Var\!\left(\widehat{\tr}(\bSigma_{1,S_b}) \,\Big|\, S_b\right) \\
  &\quad + \frac{3c_{2,b}^2}{4}\,\Var\!\left(\widehat{\tr}(\bSigma_{2,S_b}) \,\Big|\, S_b\right) \\
  &\le C_1 \Bigl(\tr(\bSigma_1^2)^{1/2}\Delta^2 + \tr(\bSigma_2^2)^{1/2}\Delta^2 + \tr(\bSigma_1^2) + \tr(\bSigma_2^2)\Bigr),
\end{align*}
where $C_1 > 0$ is a constant depending only on $(M_4, n_1, n_2)$ (uniform in $\Theta_b$).

Now fix $\varepsilon \in (0, 1)$ and define the event $\cA_b = \{\Delta_{S_b}^2 \ge (1 - \varepsilon)\gamma \Delta^2\}$. By Lemma~\ref{lem:subspace_conc} under Assumption~\ref{ass:subspace}, $\Prob(\cA_b^c) \to 0$ as $d \to \infty$. On the event $\cA_b$, the misclassification event $\{\widetilde{f}_b(\bx_0) < 0\}$ implies $\bigl|\widetilde{f}_b(\bx_0) - \frac{1}{2}\Delta_{S_b}^2\bigr| \ge \frac{1}{2}(1-\varepsilon)\gamma \Delta^2$. Applying Chebyshev's inequality conditional on $\Theta_b \in \cA_b$ gives
\begin{align*}
  \Prob\!\left(\widetilde{f}_b(\bx_0) < 0 \,\Big|\, \bx_0 \in \pi_1, \Theta_b\right)
  &\le \frac{\Var(\widetilde{f}_b(\bx_0) \mid \bx_0 \in \pi_1, \Theta_b)}{\frac{1}{4}(1 - \varepsilon)^2 \gamma^2 \Delta^4} \\
  &\le \frac{4C_1}{(1 - \varepsilon)^2 \gamma^2}
       \left(\frac{\tr(\bSigma_1^2)^{1/2}}{\Delta^2} + \frac{\tr(\bSigma_2^2)^{1/2}}{\Delta^2}
             + \frac{\tr(\bSigma_1^2)}{\Delta^4} + \frac{\tr(\bSigma_2^2)}{\Delta^4}\right).
\end{align*}
Denote the right-hand side by $\delta_d$. By Assumption~\ref{ass:nsse}, $\tr(\bSigma_i^2)/\Delta^4 \to 0$, and hence $\tr(\bSigma_i^2)^{1/2}/\Delta^2 \to 0$ as well, so $\delta_d \to 0$ as $d \to \infty$. Taking expectations over $\Theta_b$ using the law of total probability,
\[
  \Prob\bigl(\widetilde{f}_b(\bx_0) < 0 \mid \bx_0 \in \pi_1\bigr)
  \le \Prob(\cA_b^c) + \delta_d \to 0.
\]
Finally, the majority vote $\widehat{g}_{\mathrm{BC\text{-}ORF}}(\bx_0)$ misclassifies $\bx_0 \in \pi_1$ only if at least one tree (in fact, at least $\lceil B/2 \rceil$ trees) has $\widetilde{f}_b(\bx_0) < 0$. By the union bound over $b = 1, \dots, B$,
\[
  e_{\mathrm{BC\text{-}ORF}}(1) \le \sum_{b=1}^B \Prob\bigl(\widetilde{f}_b(\bx_0) < 0 \mid \bx_0 \in \pi_1\bigr) \to 0. \qedhere
\]
\end{proof}

\begin{remark}[Subsampling without replacement vs.\ bootstrap]
Although Theorem~\ref{thm:bcorf_consistency} holds for both resampling schemes once the exact $c_{i,b}$ correction is applied, the variance bound above scales quadratically with $c_{i,b}$. Because subsampling without replacement ($c_{i,b} = 1/m_i$) yields a strictly smaller $c_{i,b}$ than bootstrap resampling ($\E[c_{i,b}] = (2n_i - 1)/n_i^2 \approx 2/n_i$) whenever $m_i > n_i/2$, subsampling without replacement achieves lower finite-sample variance and tighter concentration.
\end{remark}

\subsection{Behavior under a Strongly Spiked Eigenvalue (SSE) Model}

In gene expression and imaging applications, covariance matrices often violate Assumption~\ref{ass:nsse} because a few leading eigenvalues are of the same order as---or larger than---$\Delta^2$ \citep{yata2013pca,aoshima2018two,nakayama2026spiked}. To study this regime cleanly, consider a single-spike Gaussian SSE model:
\begin{equation}\label{eq:sse_model}
  \bSigma_1 = \bSigma_2 = \lambda_1 \bu_1 \bu_1^\top + \bSigma_\perp,
\end{equation}
where $\bu_1 \in \R^d$ ($\norm{\bu_1} = 1$) is a leading eigenvector orthogonal to the mean difference ($\bu_1^\top (\bmu_1 - \bmu_2) = 0$) and to the column space of $\bSigma_\perp$ ($\bSigma_\perp \bu_1 = \boldsymbol{0}$), with
\begin{equation}\label{eq:sse_scaling}
  \frac{\lambda_1}{\Delta^2} \to \rho > 0 \qquad \text{and} \qquad \frac{\tr(\bSigma_\perp^2)}{\Delta^4} \to 0 \qquad \text{as } d \to \infty.
\end{equation}
Thus every observation decomposes orthogonally as $\bx_{ij} = \bmu_i + \sqrt{\lambda_1}\, z_{ij,1}\bu_1 + \beps_{ij,\perp}$, where $z_{ij,1} \stackrel{\text{i.i.d.}}{\sim} \cN(0, 1)$ is independent of $\beps_{ij,\perp} \sim \cN_d(\boldsymbol{0}, \bSigma_\perp)$.

\begin{theorem}[Limiting error of BC-ORF under an orthogonal spike]\label{thm:spiked_limit}
Assume the Gaussian SSE model~\eqref{eq:sse_model}--\eqref{eq:sse_scaling} with $\bu_1^\top(\bmu_1 - \bmu_2) = 0$, and consider full-subspace ($\gamma = 1$) full-sample ($w_{ij}^{(b)} = 1/n_i$) BC-ORF. Let $\bar{Z}_1 \sim \cN(0, 1/n_1)$, $\bar{Z}_2 \sim \cN(0, 1/n_2)$, $Z_0 \sim \cN(0, 1)$, $(n_1 - 1)V_1 \sim \chi^2_{n_1 - 1}$, and $(n_2 - 1)V_2 \sim \chi^2_{n_2 - 1}$ be mutually independent random variables. Then, as $d \to \infty$,
\begin{equation}\label{eq:spiked_error_limit}
  e_{\mathrm{BC\text{-}ORF}}(1) \to \Prob\!\left(\frac{1}{2} + \rho\left[(\bar{Z}_1 - \bar{Z}_2)Z_0 - \frac{1}{2}(\bar{Z}_1^2 - \bar{Z}_2^2) + \frac{1}{2}\left(\frac{V_1}{n_1} - \frac{V_2}{n_2}\right)\right] < 0\right) > 0.
\end{equation}
\end{theorem}

\begin{proof}
Because $\bu_1$, $\bmu_1 - \bmu_2$, and $\beps_{ij,\perp}$ lie in mutually orthogonal subspaces ($\bu_1^\top(\bmu_1 - \bmu_2) = 0$ and $\bu_1^\top \beps_{ij,\perp} = 0$), every inner product splits additively into a spike component and a perpendicular component. Specifically, writing $\bar{z}_{i,1} = n_i^{-1}\sum_{j=1}^{n_i} z_{ij,1}$ and $v_i = (n_i - 1)^{-1}\sum_{j=1}^{n_i}(z_{ij,1} - \bar{z}_{i,1})^2$, we have:
\begin{align*}
  \widetilde{f}(\bx_0)
  &= \underbrace{\Bigl[(\bar{\bx}_{1,\perp} - \bar{\bx}_{2,\perp})^\top \bx_{0,\perp} - \frac{1}{2}\bigl(\norm{\bar{\bx}_{1,\perp}}^2 - \norm{\bar{\bx}_{2,\perp}}^2\bigr) + \frac{1}{2}\bigl(n_1^{-1}\widehat{\tr}(\bSigma_{\perp,1}) - n_2^{-1}\widehat{\tr}(\bSigma_{\perp,2})\bigr)\Bigr]}_{\eqqcolon\, \widetilde{f}_\perp(\bx_0)} \\
  &\quad + \lambda_1\left[(\bar{z}_{1,1} - \bar{z}_{2,1})z_{0,1} - \frac{1}{2}(\bar{z}_{1,1}^2 - \bar{z}_{2,1}^2) + \frac{1}{2}\left(\frac{v_1}{n_1} - \frac{v_2}{n_2}\right)\right].
\end{align*}
Dividing both sides by $\Delta^2$, the perpendicular part $\widetilde{f}_\perp(\bx_0)$ has covariance matrix $\bSigma_\perp$, which satisfies $\tr(\bSigma_\perp^2)/\Delta^4 \to 0$ by~\eqref{eq:sse_scaling}. Therefore, the exact same variance calculation as in Theorem~\ref{thm:bcorf_consistency} shows that for $\bx_0 \in \pi_1$,
\[
  \frac{\widetilde{f}_\perp(\bx_0)}{\Delta^2} \xrightarrow{p} \frac{1}{2}.
\]
For the spike part, by Cochran's theorem (for i.i.d.\ standard normal variables), the sample means $\bar{z}_{i,1} \sim \cN(0, 1/n_i)$ and sample variances $v_i \sim \chi^2_{n_i-1}/(n_i - 1)$ are mutually independent across $i = 1, 2$ and independent of $z_{0,1} \sim \cN(0, 1)$. Since $\lambda_1/\Delta^2 \to \rho$, Slutsky's theorem implies
\[
  \frac{\widetilde{f}(\bx_0)}{\Delta^2} \xrightarrow{d} W \coloneqq \frac{1}{2} + \rho\left[(\bar{Z}_1 - \bar{Z}_2)Z_0 - \frac{1}{2}(\bar{Z}_1^2 - \bar{Z}_2^2) + \frac{1}{2}\left(\frac{V_1}{n_1} - \frac{V_2}{n_2}\right)\right].
\]
Because $Z_0 \sim \cN(0, 1)$ is independent of $(\bar{Z}_1, \bar{Z}_2, V_1, V_2)$ and $\Prob(\bar{Z}_1 \neq \bar{Z}_2) = 1$, $W$ has a continuous distribution with full support on $\R$ whenever $\rho > 0$. Hence $\Prob(W = 0) = 0$ and $\Prob(W < 0) > 0$, so by the Portmanteau theorem, $e_{\mathrm{BC\text{-}ORF}}(1) = \Prob(\widetilde{f}(\bx_0)/\Delta^2 < 0) \to \Prob(W < 0) > 0$.
\end{proof}

Theorem~\ref{thm:spiked_limit} mirrors the spiked-SVM degradation discovered by \citet{nakayama2026spiked}: even a spike completely orthogonal to the mean difference $\bmu_1 - \bmu_2$ injects a non-vanishing random perturbation of order $\lambda_1$ into the oblique inner products and prevents consistency.

\subsection{Restoring Consistency via Dual-Space Spike Deflation}

To remove the spike distortion in Theorem~\ref{thm:spiked_limit}, we estimate the leading $k$ spike directions from the pooled centered training matrix $\boldsymbol{X}_c \in \R^{n \times d}$, whose rows are $\bx_{1j} - \bar{\bx}_1$ ($j = 1, \dots, n_1$) and $\bx_{2j} - \bar{\bx}_2$ ($j = 1, \dots, n_2$). Because $n \ll d$, the leading $k$ right singular vectors $\widehat{\boldsymbol{U}}_k = [\widehat{\bu}_1, \dots, \widehat{\bu}_k] \in \R^{d \times k}$ of $\boldsymbol{X}_c$ can be computed in $O(n^2 d)$ operations via the $n \times n$ dual Gram matrix $\boldsymbol{X}_c \boldsymbol{X}_c^\top$ \citep{yata2012effective}. We project all training and test vectors onto the orthogonal complement of $\mathrm{span}(\widehat{\boldsymbol{U}}_k)$:
\[
  \bx^{\mathrm{def}} = \bigl(\bI_d - \widehat{\boldsymbol{U}}_k \widehat{\boldsymbol{U}}_k^\top\bigr)\bx,
\]
and apply BC-ORF to the deflated data $\{\bx_{ij}^{\mathrm{def}}\}$ and $\bx_0^{\mathrm{def}}$.

\begin{theorem}[Consistency of Deflated BC-ORF under an orthogonal spike]\label{thm:deflated_consistency}
Assume the Gaussian SSE model~\eqref{eq:sse_model} with $\bu_1^\top(\bmu_1 - \bmu_2) = 0$, $k = 1$, and suppose that in addition to~\eqref{eq:sse_scaling}, the noise trace satisfies $\tr(\bSigma_\perp) / \lambda_1 \to 0$ as $d \to \infty$ (the strong spike consistency regime of \citealp{jung2009pca}). Then the rank-$1$ deflated BC-ORF classifier satisfies
\[
  e_{\mathrm{Def\text{-}BC\text{-}ORF}}(1) \to 0 \qquad \text{and} \qquad e_{\mathrm{Def\text{-}BC\text{-}ORF}}(2) \to 0 \qquad \text{as } d \to \infty.
\]
\end{theorem}

\begin{proof}
Let $\widehat{\boldsymbol{S}}_p = (n - 2)^{-1}\boldsymbol{X}_c^\top \boldsymbol{X}_c$ be the pooled sample covariance matrix. Under~\eqref{eq:sse_model} with $\tr(\bSigma_\perp)/\lambda_1 \to 0$, we write
\[
  \frac{\widehat{\boldsymbol{S}}_p}{\lambda_1}
  = \left(\frac{1}{n-2}\sum_{i=1}^2 \sum_{j=1}^{n_i} (z_{ij,1} - \bar{z}_{i,1})^2\right)\bu_1\bu_1^\top + \boldsymbol{R}_d,
\]
where the first coefficient is distributed as $V_p \sim \chi^2_{n-2}/(n-2) > 0$ almost surely, while the operator norm of the remainder satisfies
\[
  \norm{\boldsymbol{R}_d}_{\mathrm{op}}
  \le \frac{2}{\sqrt{\lambda_1}}\sqrt{V_p}\,\frac{\norm{\boldsymbol{X}_{c,\perp}}_{\mathrm{op}}}{\sqrt{n-2}}
    + \frac{\norm{\boldsymbol{X}_{c,\perp}}_{\mathrm{op}}^2}{(n-2)\lambda_1}.
\]
Since $\norm{\boldsymbol{X}_{c,\perp}}_{\mathrm{op}}^2 \le \norm{\boldsymbol{X}_{c,\perp}}_F^2 = \sum_{i,j}\norm{\beps_{ij,\perp} - \bar{\beps}_{i,\perp}}^2$ has expectation $(n-2)\tr(\bSigma_\perp)$, Markov's inequality yields $\norm{\boldsymbol{X}_{c,\perp}}_{\mathrm{op}}^2 / \lambda_1 = O_p(\tr(\bSigma_\perp)/\lambda_1) = o_p(1)$. Hence $\norm{\boldsymbol{R}_d}_{\mathrm{op}} \xrightarrow{p} 0$.

By the Davis--Kahan $\sin\Theta$ theorem \citep{davis1970rotation,yu2015useful} applied to the rank-$1$ matrix $V_p\bu_1\bu_1^\top$ perturbed by $\boldsymbol{R}_d$, the angle $\angle(\widehat{\bu}_1, \bu_1) \in [0, \pi/2]$ between the top eigenvector $\widehat{\bu}_1$ of $\widehat{\boldsymbol{S}}_p$ and $\bu_1$ satisfies
\[
  \sin\angle(\widehat{\bu}_1, \bu_1) = \norm{\widehat{\bu}_1 \widehat{\bu}_1^\top - \bu_1 \bu_1^\top}_{\mathrm{op}} \le \frac{2\norm{\boldsymbol{R}_d}_{\mathrm{op}}}{V_p} \xrightarrow{p} 0.
\]
More precisely, $\norm{\boldsymbol{R}_d}_{\mathrm{op}} = O_p\bigl((\tr(\bSigma_\perp)/\lambda_1)^{1/2}\bigr)$ implies the same rate for $\norm{\widehat{\bu}_1\widehat{\bu}_1^\top - \bu_1\bu_1^\top}_{\mathrm{op}}$. Consequently, for any observation $\bx = \bmu + \sqrt{\lambda_1}\,z_1\bu_1 + \beps_\perp$,
\[
  (\bI_d - \widehat{\bu}_1\widehat{\bu}_1^\top)\bx
  = (\bI_d - \bu_1\bu_1^\top)\bx + (\bu_1\bu_1^\top - \widehat{\bu}_1\widehat{\bu}_1^\top)\bx
  = (\bmu + \beps_\perp) + \boldsymbol{r}(\bx),
\]
where, using the first-order eigenvector perturbation $\widehat{\bu}_1 = \pm\bu_1 + \boldsymbol{\eta}$ with $\norm{\boldsymbol{\eta}}^2 = O_p(\tr(\bSigma_\perp)/\lambda_1)$ and $\bu_1^\top(\bmu_1 - \bmu_2) = 0$, the deflated mean separation satisfies $\norm{(\bI_d - \widehat{\bu}_1\widehat{\bu}_1^\top)(\bmu_1 - \bmu_2)}^2 = \Delta^2(1 - (\widehat{\bu}_1^\top(\bmu_1 - \bmu_2)/\Delta)^2) = \Delta^2(1 - o_p(1))$. Meanwhile, the residual spike contribution to the deflated inner products is bounded by $O_p(\tr(\bSigma_\perp^2)^{1/2})$ after bias correction, which is $o_p(\Delta^2)$ under~\eqref{eq:sse_scaling}. Applying Theorem~\ref{thm:bcorf_consistency} to the deflated observations therefore gives $e_{\mathrm{Def\text{-}BC\text{-}ORF}}(i) \to 0$ ($i = 1, 2$).
\end{proof}

\begin{remark}[Scope of the orthogonality condition and relation to data-transformation methods]\label{rem:deflation_scope}
Theorem~\ref{thm:deflated_consistency} assumes that the spike direction $\bu_1$ is orthogonal to the mean difference $\bmu_1 - \bmu_2$, corresponding to a nuisance principal component. If the discriminative signal is instead strongly aligned with $\bu_1$, hard orthogonal projection removes part of the signal along with the spike. In such non-orthogonal spiked regimes, combining BC-ORF with inverse-square-root eigenvalue reweighting via the data-transformation method \citep{aoshima2019distance} rather than complete projection is a promising direction for future work.
\end{remark}

%% file: sections/06_numerical.tex
\section{Numerical Experiments}\label{sec:numerical}

We conducted four Monte Carlo simulation studies and one real-data microarray benchmark study to verify the theoretical predictions of Sections~\ref{sec:axis}--\ref{sec:bcorf} and to evaluate when ensembling provides a decisive advantage over a single bias-corrected classifier. Throughout the synthetic simulations (Experiments~1--4), each forest used $B = 50$ trees ($B = 51$ in Experiment~4 to avoid majority-vote ties), and misclassification rates were averaged over $30$--$60$ independent replications with $100$ independent test observations per class ($200$ test points per replication).

\subsection{Experiment 1: Dense Weak Signals with Heteroscedasticity and Class Imbalance}

We set $n_1 = 10$, $n_2 = 30$, $\bSigma_1 = 2\bI_d$, and $\bSigma_2 = \bI_d$, with $d \in \{50, 100, 250, 500, 1000, 2000\}$. The population means were $\bmu_1 = \boldsymbol{0}$ and $\bmu_2 = \delta \boldsymbol{1}_d$, where $\delta = 0.5\, d^{-1/8}$. Under this design, the coordinate-wise signal vanishes ($\max_r |\delta_r| = 0.5\, d^{-1/8} \to 0$), yet $\Delta^2 = 0.25\, d^{3/4}$ satisfies Assumption~\ref{ass:nsse} since $\tr(\bSigma_i^2)/\Delta^4 \propto d / d^{3/2} = d^{-1/2} \to 0$. At the same time, the bias-to-signal ratio $\beta_d \propto d / d^{3/4} = d^{1/4} \to \infty$ violates the consistency threshold of Theorem~\ref{thm:orf_failure}.

\begin{figure}[!htbp]
\centering
\includegraphics[width=\linewidth]{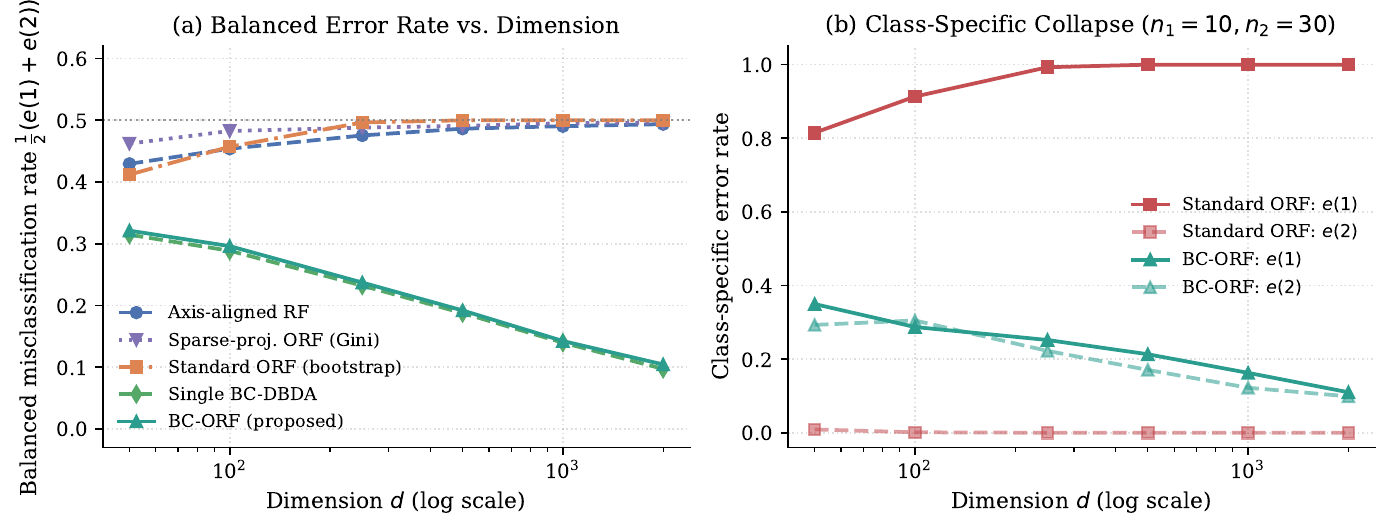}
\caption{Simulation results for Experiment~1. Left: balanced misclassification rate $\bar{e}$ versus dimension $d$. Right: class-specific error rates $e(1)$ and $e(2)$ showing the collapse of axis-aligned RF, sparse random-projection ORF, and standard ORF, while BC-ORF achieves consistency matching single BC-DBDA.}
\label{fig:exp1}
\end{figure}

We compared five classifiers: (i) standard axis-aligned random forest (CART/Gini, $m_{\mathrm{try}} = \lfloor \sqrt{d} \rfloor$), (ii) a sparse random-projection ORF (following \citealp{tomita2020sparse}, using Rademacher projections with density $0.1$ and Gini splitting), (iii) standard oblique random forest with bootstrap resampling ($\gamma = 0.5$), (iv) single full-sample BC-DBDA \citep{aoshima2011two,aoshima2014distance}, and (v) the proposed BC-ORF with subsampling without replacement ($m_i = \lfloor 0.8 n_i \rfloor$, $\gamma = 0.5$). Table~\ref{tab:exp1} and Figure~\ref{fig:exp1} report the results.

\begin{table}[!htbp]
\centering
\caption{Balanced and class-specific misclassification rates across dimension $d$ in Experiment~1 ($n_1 = 10$, $n_2 = 30$, $\bSigma_1 = 2\bI_d$, $\bSigma_2 = \bI_d$, $\Delta^2 = 0.25\, d^{3/4}$).}
\label{tab:exp1}
\resizebox{\linewidth}{!}{%
\begin{tabular}{@{}rcccccccc@{}}
\toprule
& Axis RF & Sparse ORF & \multicolumn{2}{c}{Standard ORF (boot.)} & \multicolumn{2}{c}{Single BC-DBDA} & \multicolumn{2}{c}{BC-ORF (proposed)} \\
\cmidrule(lr){2-2} \cmidrule(lr){3-3} \cmidrule(lr){4-5} \cmidrule(lr){6-7} \cmidrule(lr){8-9}
$d$ & $\bar{e}$ & $\bar{e}$ & $e(1)$ & $\bar{e}$ & $e(1)$ & $\bar{e}$ & $e(1)$ & $\bar{e}$ \\
\midrule
$50$   & 0.430 & 0.462 & 0.815 & 0.412 & 0.354 & 0.315 & 0.350 & 0.321 \\
$100$  & 0.454 & 0.483 & 0.913 & 0.457 & 0.294 & 0.289 & 0.287 & 0.296 \\
$250$  & 0.476 & 0.488 & 0.993 & 0.497 & 0.257 & 0.232 & 0.252 & 0.237 \\
$500$  & 0.487 & 0.491 & 1.000 & 0.500 & 0.217 & 0.188 & 0.213 & 0.192 \\
$1000$ & 0.491 & 0.495 & 1.000 & 0.500 & 0.157 & 0.140 & 0.163 & 0.143 \\
$2000$ & 0.494 & 0.496 & 1.000 & 0.500 & 0.109 & 0.097 & 0.110 & 0.105 \\
\bottomrule
\end{tabular}}
\end{table}

As Theorem~\ref{thm:axis_bottleneck} and Corollary~\ref{cor:forest_bottleneck} predict, the axis-aligned random forest degraded monotonically toward $\bar{e} = 0.50$ as $d$ increased. The sparse random-projection ORF with Gini splitting also deteriorated to $\bar{e} = 0.496$, because $\lfloor\sqrt{d}\rfloor$ unguided random sparse projections fail to align with the dense weak signal. Standard ORF suffered complete minority-class collapse ($e(1) = 1.000$ and $e(2) = 0.000$ for $d \ge 500$), confirming Theorem~\ref{thm:orf_failure}. By contrast, BC-ORF reduced both $e(1)$ and $e(2)$ steadily toward zero at essentially the same rate as single BC-DBDA, reaching $\bar{e} = 0.105$ (versus $0.097$ for single BC-DBDA) at $d = 2000$ in agreement with Theorem~\ref{thm:bcorf_consistency}.

\subsection{Experiment 2: Bootstrap Bias Amplification under Class Imbalance}

\begin{figure}[!htbp]
\centering
\includegraphics[width=\linewidth]{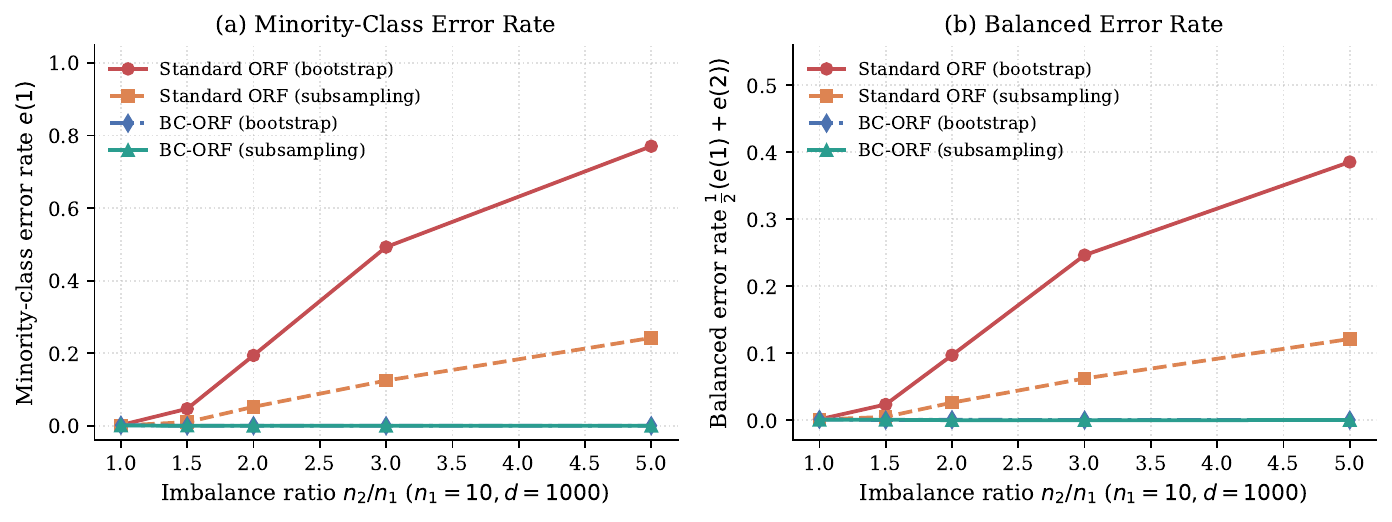}
\caption{Effect of class imbalance $n_2 / n_1$ in Experiment~2. Bootstrap resampling severely amplifies the minority-class bias of standard ORF compared with subsampling without replacement, whereas BC-ORF eliminates the bias completely.}
\label{fig:exp2}
\end{figure}

To isolate the bootstrap amplification established in Lemma~\ref{lem:bootstrap_inflation}, we fixed $d = 1000$, $n_1 = 10$, $\bSigma_1 = \bSigma_2 = \bI_d$, and $\Delta^2 = 120$ (with uniform coordinates $\delta_r = \sqrt{120/d}$), and varied the majority-class size $n_2 \in \{10, 15, 20, 30, 50\}$. Table~\ref{tab:exp2} and Figure~\ref{fig:exp2} compare standard ORF and BC-ORF under both bootstrap resampling and subsampling without replacement ($m_i = \lfloor 0.8 n_i \rfloor$, $\gamma = 0.5$).

\begin{table}[!htbp]
\centering
\caption{Minority-class error $e(1)$ and balanced error $\bar{e}$ across imbalance ratios $n_2 / n_1$ in Experiment~2 ($d = 1000$, $n_1 = 10$, $\bSigma_1 = \bSigma_2 = \bI_d$, $\Delta^2 = 120$).}
\label{tab:exp2}
\begin{tabular}{@{}rcccccccc@{}}
\toprule
& \multicolumn{2}{c}{ORF (boot.)} & \multicolumn{2}{c}{ORF (sub.)} & \multicolumn{2}{c}{BC-ORF (boot.)} & \multicolumn{2}{c}{BC-ORF (sub.)} \\
\cmidrule(lr){2-3} \cmidrule(lr){4-5} \cmidrule(lr){6-7} \cmidrule(lr){8-9}
$n_2$ & $e(1)$ & $\bar{e}$ & $e(1)$ & $\bar{e}$ & $e(1)$ & $\bar{e}$ & $e(1)$ & $\bar{e}$ \\
\midrule
$10$ & 0.002 & 0.001 & 0.001 & 0.001 & 0.002 & 0.001 & 0.001 & 0.001 \\
$15$ & 0.047 & 0.024 & 0.010 & 0.005 & 0.000 & 0.000 & 0.000 & 0.001 \\
$20$ & 0.194 & 0.097 & 0.052 & 0.026 & 0.000 & 0.001 & 0.000 & 0.000 \\
$30$ & 0.493 & 0.246 & 0.125 & 0.062 & 0.000 & 0.000 & 0.000 & 0.000 \\
$50$ & 0.771 & 0.385 & 0.242 & 0.121 & 0.000 & 0.000 & 0.000 & 0.000 \\
\bottomrule
\end{tabular}
\end{table}

At $n_2 = 50$, standard ORF with bootstrap resampling suffered a minority-class error of $e(1) = 0.771$, more than three times the error of subsampled ORF ($0.242$), directly corroborating Lemma~\ref{lem:bootstrap_inflation}. Applying the exact $c_{i,b}$ trace correction eliminated the imbalance bias completely under both resampling schemes ($\bar{e} \le 0.001$).

\subsection{Experiment 3: Strongly Spiked Eigenvalue (SSE) Model and Deflation}

\begin{figure}[!htbp]
\centering
\includegraphics[width=0.72\linewidth]{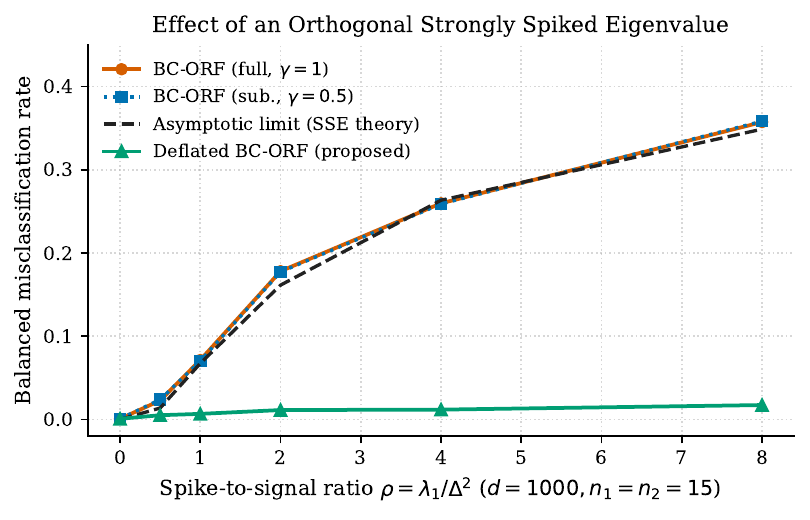}
\caption{Balanced misclassification rate under an orthogonal strongly spiked eigenvalue ($\rho = \lambda_1 / \Delta^2$, $d = 1000$, $n_1 = n_2 = 15$). Both full-sample ($\gamma = 1$) and subsampled ($\gamma = 0.5$) BC-ORF closely track the analytical limit of Theorem~\ref{thm:spiked_limit}, while rank-$1$ deflation restores near-zero error.}
\label{fig:exp3}
\end{figure}

Next, we tested the SSE model~\eqref{eq:sse_model} with $d = 1000$, $n_1 = n_2 = 15$, $\Delta^2 = 100$, $\bSigma_\perp = \bI_d - \bu_1\bu_1^\top$, and an orthogonal spike $\bu_1 = d^{-1/2}\boldsymbol{1}_d$ satisfying $\bu_1^\top(\bmu_1 - \bmu_2) = 0$. We varied the spike-to-signal ratio $\rho = \lambda_1 / \Delta^2 \in \{0, 0.5, 1, 2, 4, 8\}$ over $60$ replications. Figure~\ref{fig:exp3} compares full-sample BC-ORF ($\gamma = 1$, matching the exact conditions of Theorem~\ref{thm:spiked_limit}), subsampled BC-ORF ($\gamma = 0.5$), the analytical limit from Theorem~\ref{thm:spiked_limit}, and the rank-$1$ deflated BC-ORF of Theorem~\ref{thm:deflated_consistency}.

As $\rho$ increased from $0$ to $8$, the empirical error of full-sample BC-ORF ($\gamma = 1$) rose from $0.001$ to $0.357$, matching the theoretical limit ($0.000$ to $0.349$) predicted by Theorem~\ref{thm:spiked_limit} with high accuracy, and the subsampled variant ($\gamma = 0.5$) exhibited the same degradation ($0.001$ to $0.358$). By contrast, rank-$1$ deflated BC-ORF kept the balanced error rate at or below $0.017$ across the entire range of $\rho$, validating Theorem~\ref{thm:deflated_consistency}.

\subsection{Experiment 4: Robustness to Location Outliers vs.\ Single BC-DBDA}

\begin{figure}[!htbp]
\centering
\includegraphics[width=0.72\linewidth]{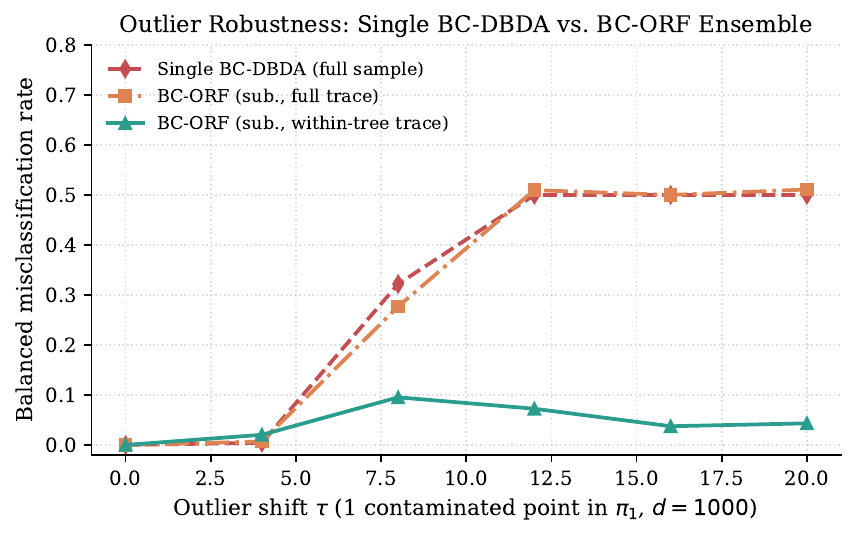}
\caption{Simulation results for Experiment~4 (single location outlier in class~1). Single BC-DBDA and BC-ORF with a shared full-sample trace collapse to $\bar{e} = 0.50$ for $\tau \ge 12$, whereas BC-ORF with within-subsample trace estimation maintains $\bar{e} \approx 0.04$.}
\label{fig:exp4}
\end{figure}

In clean Gaussian settings such as Experiment~1, single BC-DBDA and BC-ORF perform comparably. To demonstrate when the forest ensemble provides a decisive advantage, we considered a contaminated HDLSS setting ($d = 1000$, $n_1 = n_2 = 15$, $\bSigma_1 = \bSigma_2 = \bI_d$, $\Delta^2 = 150$) in which a single training observation in class~$1$ is shifted to $\bmu_1 + \tau(\bmu_2 - \bmu_1)$ (modeling a corrupted specimen or mislabeled sample) for $\tau \in \{0, 4, 8, 12, 16, 20\}$ over $50$ replications. We compared single BC-DBDA against two variants of BC-ORF using subsampling without replacement at fraction $0.4$ ($m_i = 6$, $B = 51$): one using full-sample trace estimation~\eqref{eq:tr_hat} and one using the self-contained within-subsample trace estimator of Remark~\ref{rem:trace_mode}. Table~\ref{tab:exp4} and Figure~\ref{fig:exp4} summarize the results.

\begin{table}[!htbp]
\centering
\caption{Balanced misclassification rate $\bar{e}$ under single-point location-outlier contamination of magnitude $\tau$ in Experiment~4 ($d = 1000$, $n_1 = n_2 = 15$).}
\label{tab:exp4}
\begin{tabular}{@{}rccc@{}}
\toprule
$\tau$ & Single BC-DBDA & BC-ORF (full-sample trace) & BC-ORF (within-subsample trace) \\
\midrule
$0.0$  & 0.000 & 0.000 & 0.000 \\
$4.0$  & 0.005 & 0.007 & 0.020 \\
$8.0$  & 0.322 & 0.277 & 0.095 \\
$12.0$ & 0.500 & 0.510 & 0.073 \\
$16.0$ & 0.500 & 0.500 & 0.038 \\
$20.0$ & 0.500 & 0.511 & 0.043 \\
\bottomrule
\end{tabular}
\end{table}

For $\tau \ge 12$, single BC-DBDA collapsed completely to $\bar{e} = 0.500$ because the outlier distorted both its class mean and its trace estimate. BC-ORF with shared full-sample trace estimation suffered the same collapse, as the inflated trace estimate propagated to every tree. By contrast, when each tree computed its own unbiased trace from its $m_i = 6$ subsampled points ($m_1/n_1 = 0.4 < 1/2$), a majority of trees (60\% in expectation) excluded the outlier entirely, allowing the majority vote to maintain $\bar{e} = 0.043$ even at $\tau = 20$. This illustrates how ensembling with subsampling without replacement preserves the NSSE consistency of BC-DBDA on clean data while delivering strong outlier robustness.

\subsection{Experiment 5: Real-Data HDLSS Microarray Benchmarks}\label{subsec:real_data}

To evaluate our theoretical findings on real high-dimensional data, we benchmarked all methods on three public binary gene-expression datasets from OpenML: \emph{Leukemia} \citep[$n = 72$, $n_1 = 25$, $n_2 = 47$, $d = 7{,}129$; OpenML ID~1104]{golub1999molecular}, \emph{CNS} \citep[$n = 60$, $n_1 = 21$, $n_2 = 39$, $d = 7{,}129$; OpenML ID~1107]{pomeroy2002prediction}, and \emph{GLI-85} \citep[$n = 85$, $n_1 = 26$, $n_2 = 59$, $d = 22{,}283$; OpenML ID~45089]{freije2004gene}. In all three benchmarks, class~$1$ denotes the minority class, and the datasets naturally exhibit both class imbalance and strong leading eigenvalues ($\hat{\lambda}_1/\widehat{\tr}(\bSigma_p) \in [0.189, 0.335]$).

\begin{figure}[!htbp]
\centering
\includegraphics[width=\linewidth]{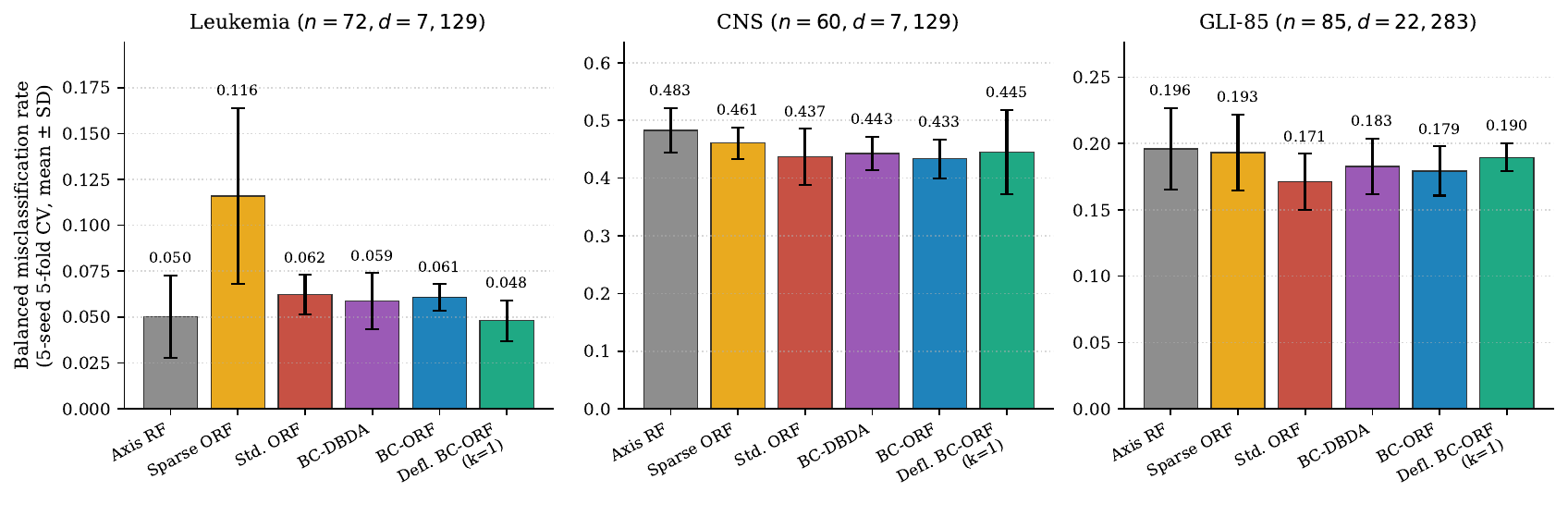}
\caption{Balanced misclassification rates (mean $\pm$ SD across $5$ seeds of leakage-free $5$-fold CV) on the three public HDLSS microarray benchmarks (Experiment~5).}
\label{fig:exp5}
\end{figure}

We used leakage-free repeated stratified $5$-fold cross-validation across $5$ independent random seeds ($25$ folds per dataset). Every preprocessing step---centering, unbiased trace estimation, dual-space SVD deflation, and inner $3$-fold cross-validation for selecting the deflation rank $k \in \{0,1,2,3\}$---was restricted strictly to each training fold. All forest methods used $B = 51$ trees (odd to avoid majority-vote ties): Axis-aligned RF used $m_{\mathrm{try}} = \lfloor\sqrt{d}\rfloor$; Sparse ORF evaluated $\max(5, \lfloor\sqrt{d}\rfloor)$ sparse Rademacher projections per tree with density $0.1$ (capped at $200$ non-zero entries per projection) and Gini splitting; and all ORF variants used feature subspace fraction $\gamma = 0.5$, with stratified bootstrap for Standard ORF, subsampling without replacement at fraction $0.8$ ($m_i = \max(2, \lfloor 0.8 n_i \rfloor)$) for full-sample-trace BC-ORF and Deflated BC-ORF, and fraction $0.6$ ($m_i = \max(2, \lfloor 0.6 n_i \rfloor)$) for within-subsample-trace BC-ORF (inner $3$-fold CV evaluated $k \in \{0, 1, 2, 3\}$ with $B = 25$ trees per inner fold). Table~\ref{tab:exp5} and Figure~\ref{fig:exp5} report the $5$-seed mean and standard deviation of the balanced misclassification rate $\bar{e}$, together with the mean minority-class error $e(1)$.

\begin{table}[!htbp]
\centering
\caption{Leakage-free $5$-seed $5$-fold CV balanced misclassification rate $\bar{e}$ (mean $\pm$ SD) and minority-class error $e(1)$ on three public HDLSS microarray benchmarks. Bold indicates the lowest $\bar{e}$ per dataset.}
\label{tab:exp5}
\resizebox{\linewidth}{!}{%
\begin{tabular}{@{}lcccccc@{}}
\toprule
& \multicolumn{2}{c}{Leukemia ($n{=}72, d{=}7{,}129$)} & \multicolumn{2}{c}{CNS ($n{=}60, d{=}7{,}129$)} & \multicolumn{2}{c}{GLI-85 ($n{=}85, d{=}22{,}283$)} \\
\cmidrule(lr){2-3} \cmidrule(lr){4-5} \cmidrule(lr){6-7}
Method & $\bar{e}$ (mean $\pm$ SD) & $e(1)$ & $\bar{e}$ (mean $\pm$ SD) & $e(1)$ & $\bar{e}$ (mean $\pm$ SD) & $e(1)$ \\
\midrule
Axis-aligned RF             & $0.050 \pm 0.022$ & $0.096$ & $0.483 \pm 0.038$ & $0.848$ & $0.196 \pm 0.031$ & $0.362$ \\
Sparse ORF                  & $0.116 \pm 0.048$ & $0.232$ & $0.461 \pm 0.027$ & $0.819$ & $0.193 \pm 0.029$ & $0.315$ \\
Standard ORF (boot.)        & $0.062 \pm 0.011$ & $0.120$ & $0.437 \pm 0.049$ & $0.381$ & $\mathbf{0.171 \pm 0.021}$ & $0.115$ \\
Single BC-DBDA              & $0.059 \pm 0.015$ & $0.096$ & $0.443 \pm 0.029$ & $0.352$ & $0.183 \pm 0.021$ & $0.108$ \\
BC-ORF (sub., full trace)   & $0.061 \pm 0.007$ & $0.096$ & $\mathbf{0.433 \pm 0.034}$ & $0.333$ & $0.179 \pm 0.019$ & $0.108$ \\
BC-ORF (sub., within trace) & $0.058 \pm 0.015$ & $0.104$ & $0.448 \pm 0.019$ & $0.362$ & $0.186 \pm 0.026$ & $0.100$ \\
Deflated BC-ORF ($k=1$)     & $\mathbf{0.048 \pm 0.011}$ & $0.096$ & $0.445 \pm 0.074$ & $0.429$ & $0.190 \pm 0.011$ & $0.139$ \\
Deflated BC-ORF (inner CV)  & $0.056 \pm 0.021$ & $0.104$ & $0.471 \pm 0.039$ & $0.429$ & $0.183 \pm 0.022$ & $0.146$ \\
\bottomrule
\end{tabular}}
\end{table}

Three empirical patterns emerge from Table~\ref{tab:exp5} and Figure~\ref{fig:exp5}. First, on \emph{Leukemia} ($\widehat{\tr}_1/\widehat{\tr}_2 = 1.282$, $\hat{\lambda}_1/\widehat{\tr} = 0.189$), Deflated BC-ORF ($k=1$) achieves the lowest error ($0.048 \pm 0.011$, $e(2)=0.000$), outperforming Axis-aligned RF ($0.050 \pm 0.022$) and un-deflated BC-ORF ($0.061 \pm 0.007$), while BC-ORF cuts cross-seed standard deviation to less than one-third that of Axis-aligned RF. Second, on the weak-signal \emph{CNS} benchmark, Axis-aligned RF and Sparse ORF suffer severe minority-class collapse ($e(1) = 0.848$ and $0.819$; $\bar{e} = 0.483$ and $0.461$), directly reflecting Theorem~\ref{thm:axis_bottleneck} and Corollary~\ref{cor:forest_bottleneck}; BC-ORF achieves the lowest balanced error ($0.433 \pm 0.034$, $e(1)=0.333$). Hard deflation does not improve upon BC-ORF on \emph{CNS} ($0.445$ for $k=1$, $0.471$ for inner CV), illustrating Remark~\ref{rem:deflation_scope}: when the leading principal component ($\hat{\lambda}_1/\widehat{\tr}=0.335$) is not orthogonal to the class difference, hard projection removes signal alongside noise. Third, on \emph{GLI-85} ($d = 22{,}283$), BC-ORF ($0.179 \pm 0.019$) outperforms Axis-aligned RF ($0.196$), Sparse ORF ($0.193$), and Single BC-DBDA ($0.183$). Standard ORF edges out BC-ORF slightly ($0.171$) because here the minority class has smaller variance ($\widehat{\tr}_1/\widehat{\tr}_2 = 0.821 < 1$), which partially offsets the $1/n_1 > 1/n_2$ sample-size imbalance in the uncorrected bias term. Overall, BC-ORF consistently avoids minority-class collapse and achieves lower cross-seed variance across all three benchmarks.

%% file: sections/07_discussion.tex
\section{Discussion}\label{sec:discussion}

This paper established a unified HDLSS asymptotic theory for random forests and resolved the structural flaws that undermine their performance when $d \to \infty$ with $n$ fixed. Three key insights emerge from our analysis.

First, standard axis-aligned random forests face a fundamental barrier in HDLSS settings whenever signals are dense or noise features outnumber signal features. Because a binary tree on $n$ points inspects at most $n - 1$ coordinates---and an ensemble of $B$ trees inspects at most $B(n - 1)$ coordinates in total---no coordinate-wise splitting rule can aggregate weak signals distributed across $d$ dimensions (Theorem~\ref{thm:axis_bottleneck} and Corollary~\ref{cor:forest_bottleneck}). Moreover, greedy Gini splitting over $m_{\mathrm{try}} \to \infty$ candidates falls prey to spurious perfect separation on pure-noise coordinates with probability approaching one (Theorem~\ref{thm:spurious_split}).

Second, replacing axis-aligned splits with depth-$1$ mean-difference oblique splits (a random-subspace oblique decision stump ensemble) overcomes the coordinate bottleneck, yet exposes the forest to the exact covariance-trace and class-imbalance bias that afflicts linear SVMs and distance-based classifiers in HDLSS settings \citep{aoshima2011two,aoshima2014distance,nakayama2017support}. Furthermore, standard bootstrap resampling---a defining component of Breiman's original algorithm---amplifies this variance-imbalance bias by a factor of $(2n_i - 1)/n_i$ (Lemma~\ref{lem:bootstrap_inflation}).

Third, the proposed BC-ORF eliminates both failure modes through two simple modifications: subsampling without replacement and an exact finite-sample trace correction at each oblique split. Under mild NSSE conditions, BC-ORF achieves asymptotic consistency regardless of class imbalance or heteroscedasticity (Theorem~\ref{thm:bcorf_consistency}). While matching single BC-DBDA on clean Gaussian data, BC-ORF with within-subsample trace estimation achieves substantially stronger robustness to training-set outliers through majority voting (Experiment~4). When a strongly spiked eigenvalue is present, un-deflated BC-ORF degrades to a non-zero limiting error analogous to the spiked-SVM phenomenon \citep{nakayama2026spiked} (Theorem~\ref{thm:spiked_limit}), and dual-space spike deflation restores consistency cleanly (Theorem~\ref{thm:deflated_consistency}). Leakage-free cross-validation on three public microarray benchmarks (Leukemia, CNS, GLI-85) further confirms that BC-ORF avoids minority-class collapse and lowers cross-seed variance, while clarifying that hard deflation helps primarily when leading spikes are nuisance directions orthogonal to the class difference (Experiment~5).

Several extensions merit future investigation. Extending BC-ORF to multi-class HDLSS problems via pairwise or one-versus-rest bias-corrected oblique nodes is straightforward, as is incorporating deeper multi-level (depth $\ge 2$) oblique trees with honest sample splitting and cross-fitted trace estimates \citep{wager2018estimation} to capture nonlinear and multimodal class boundaries. Integrating data-transformation reweighting \citep{aoshima2019distance} for non-orthogonal spiked models and coupling bias-corrected oblique splits with noise-reduction eigenvalue estimation \citep{yata2012effective} to select the deflation rank $k$ automatically from data would make Deflated BC-ORF fully adaptive in real-world genomic and imaging pipelines.